\documentclass{article}

\PassOptionsToPackage{numbers,sort&compress}{natbib}

\usepackage{icwm}

\usepackage[utf8]{inputenc} %
\usepackage[T1]{fontenc}    %
\usepackage{hyperref}       %
\usepackage{url}            %
\usepackage{booktabs}       %
\usepackage{amsfonts}       %
\usepackage{nicefrac}       %
\usepackage{microtype}      %
\usepackage{xcolor}         %

\usepackage{amsmath}
\usepackage{amssymb}
\usepackage{graphicx}
\usepackage{multirow}
\usepackage{caption} %
\usepackage{colortbl} %

\definecolor{wrongsign}{HTML}{FBE6E2}
\definecolor{rightsign}{HTML}{DCE8F5}
\definecolor{probefail}{HTML}{69707B}
\newcommand{\leftpad}{\phantom{0}\mathopen{}} %
\newcommand{\rightpad}{\phantom{0}}

\definecolor{linkblue}{HTML}{174E8E}
\hypersetup{colorlinks=true, allcolors=linkblue}

\newcommand{\ie}{\emph{i.e.}}

\title{Reversed Action Effects in Driving World Models}

\author{%
  Jewel Benny \\
  Robotics Institute \\
  Carnegie Mellon University \\
  \texttt{jbenny@cs.cmu.edu} \\
}

\begin{document}
\maketitle

\begin{center}
\includegraphics[width=\textwidth]{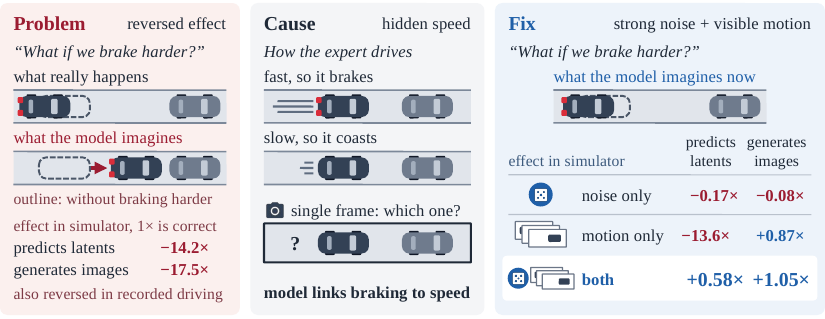}
\captionof{figure}{World models trained on an expert driver can learn the wrong effect of braking. Left: when asked to brake harder, the model imagines the car further forward, while the real car falls back. Middle: the expert brakes when it closes in fast, but a single frame only partly shows the speed, and the model attributes its effect to braking. Right: noise or visible motion alone does not reliably correct the sign, whereas both together do so if the noise is sufficiently strong. With visible motion alone, the model that generates images learns the correct sign in the simulator only because of other cars. The values are the learned effect after one step (Table~\ref{tab:effect}). Distances are not to scale.}
\label{fig:teaser}
\end{center}

\begin{abstract}
World models for driving are typically trained on logs of expert drivers, and are then used to estimate the outcome of other actions. We show that such a model can learn the effect of an action with the wrong sign, which we refer to as a reversed action effect. A driver brakes when closing in on the car ahead, but a single frame only partly shows this closing speed. The model therefore attributes the effect of the speed to the action, and predicts that braking harder reduces the gap to the car ahead. In a highway simulator, the learned effect after one step is $-14$ times the true effect. It is also reversed in recorded driving, for a regression on nine datasets and for world models trained on five of them. In the simulator, noise on the actions alone does not correct the sign with a single frame, since the expert also reacts to the changes in speed that it causes. Visible motion alone is not reliable either, since the inputs that show it can reveal most of the next action. With sufficiently strong noise, both together correct the sign for models that predict latents (0.58 times the true effect) or generate images (1.05). This combination also corrects the sign when the noise is added to two of the recorded datasets in replay. Since the prediction error on expert driving does not reveal a reversed effect, world models should also be validated with varied actions. Code, models and data are available at \href{https://github.com/jewelben/reversed-action-effects}{\nolinkurl{github.com/jewelben/reversed-action-effects}}, and a project page at \href{https://jewelben.vercel.app/reversed-action-effects}{\nolinkurl{jewelben.vercel.app/reversed-action-effects}}.
\end{abstract}

\section{Introduction}
\label{sec:intro}

World models make it possible to ask what would happen if an agent took a different action~\cite{balestriero2026counterfactual}. For driving, such models are usually trained on logs of expert drivers, from which they have to learn the effect of each action~\cite{yang2025resim}. At least the direction of this effect should be correct, \ie, when a car brakes harder, the predicted gap to the car ahead should grow.

However, we find that a world model trained on expert driving can learn the opposite effect. We train a joint-embedding predictive architecture (JEPA) world model~\cite{maes2026lewm}, which predicts a learned representation (latent) of the next camera frame, on an expert driver in a simulator. We report the learned effect as a multiple of the true effect, the \emph{action-effect ratio} (AER), such that 1 is correct, 0 means that the model learns no effect on average, and a negative value has the wrong sign. After one step of 0.5\,s, this ratio is $-14$, which we refer to as a reversed action effect. As shown in Fig.~\ref{fig:teaser}, the model predicts that braking harder reduces the gap. A model that generates the next image instead learns a similar effect ($-17$). Given a single frame, the effect is also reversed in recorded driving.

This error occurs because a driver brakes when closing in on the car ahead, while a single frame only partly reveals the speeds of the cars. The model therefore attributes the effect of the hidden speed to braking, which is known in control as the bias of direct identification in closed loop~\cite{forssell1999closed}.

There are two common approaches to address this. The first is to collect data with more action variety~\cite{bateman2026aim,li2026a2jepa}, for example by adding noise to the actions of the expert. However, the noise also changes the speed of the car, and the expert reacts to this change. When the speed is hidden, the action therefore carries information about it again. For a linear model, we show that noise of any magnitude only reduces the wrong effect without changing its sign, as long as the expert has enough time to react to it. The second approach is to provide the motion to the model, for example through multiple frames and the previous actions. However, these inputs also reveal most of what the expert will do next. As its action hardly varies for the same input, little remains to learn the effect from.

In our simulator, noise alone does not correct the sign with a single frame. Visible motion alone does not correct it for models that predict latents, whereas a model that generates images learns the correct sign only if the images show other cars, to which the expert hardly reacts. When sufficiently strong noise is combined with multiple frames and the previous actions, both types of model learn the correct sign and recover more than half of the true effect. This combination also corrects the sign for recorded driving, where we change the actions and compute the trajectory again (replay).

When a model only receives a single frame, the sign can be corrected by one-step bursts, where we copy the simulator at each state visited by the expert, change one action in the copy, store the result, and discard the copy. However, only a small part of the effect is recovered over multiple steps.

In this work, we present (i) a closed-form analysis of a linear model, which shows when this known bias reverses the action effect, why noise of any magnitude does not correct its sign in steady state while the motion is hidden, and how much is required once it is visible, (ii) a study in a simulator with exact counterfactuals, which shows that strong noise and visible motion together correct the sign for two types of world model, whereas either alone is not reliable, and that one-step bursts correct it for a single frame, and (iii) an analysis of recorded driving, where the true effect is computed from the motion of the car, using a regression on nine datasets and world models on five of them, including noise added to two of them in replay.

\section{Related Work}
\label{sec:related}

\paragraph{Confounded action effects.}
When the policy that generated the data uses state that the model cannot observe, the logged action carries information about that state. In control, feedback alone can prevent the identification of a system~\cite{soderstrom1975identifiability}, and since it correlates the input with the unmeasured noise, it can also bias a direct identification irrespective of the amount of data~\cite{forssell1999closed}. Similar problems are known for partial models~\cite{rezende2020causally} and for imitation learning, where an imitator that is given past observations copies the previous action of the expert~\cite{wen2020fighting}. For world models, B.~Xu et al.~\cite{xu2026standin} show that the usual tests can report action effects even when the actions have no effect, while J.~Zhang et al.~\cite{zhang2026driving} show that driving world models ignore what the log records after the action is changed. Balestriero et al.~\cite{balestriero2026counterfactual} state two conditions for learning the effect of an action from logged data, namely that the actions depend only on what the model observes, and that they vary sufficiently. Other works combine confounded logs with interventional data~\cite{gasse2021causal} or infer the confounder from the history~\cite{ness2026cala}. We study what a world model learns when these conditions are violated in driving, and how to collect data that satisfies them.

Concurrently, Z.~Xu et al.~\cite{xu2026sign} describe reversed effects in world models for intensive care and correct them using signs known from pharmacology. Iyer~\cite{iyer2026testing} also finds wrong directions for simulated carts and a clinic, and corrects them using a rule on the direction, together with the missing state for the carts. In contrast, we derive the size of the reversed effect from the hidden state, show when noise on the actions can correct its sign, and do not require a known sign, for world models trained on driving frames. Driving world models follow instructed actions unreliably~\cite{arai2024actbench,bae2026occupancy}, for which ReSim~\cite{yang2025resim} adds simulated non-expert actions.

\paragraph{Varied actions.}
Several works show that sufficient variation of the actions is a key condition for learning their effects~\cite{bateman2026aim,zhang2026identifiability} or for recovering the latent state~\cite{liu2026causal}, assuming that the state is known or can be recovered from the observation. Adding noise to the actions during data collection also improves planning in manipulation tasks~\cite{li2026a2jepa}, can supervise the response of a model to its actions~\cite{won2026affect}, and often reduces the error of the imagined action effects~\cite{gaggar2026consequences}. However, a large error does not show whether an effect is reversed or too strong, and the action sensitivity of a model~\cite{vasilev2026geometry,singh2026action} does not show its sign. For models trained on random actions, the effects on other agents are on average too weak, but not reversed~\cite{donaghy2026reactive}, and several video models for manipulation also respond too weakly~\cite{co2026worldsimprobe}. For a linear model in steady state, we show that such noise does not correct the sign when the resulting motion is hidden. Closest to our bursts are the simulator ``forks'' of Wu et al.~\cite{wu2026fork}, which execute two actions from one state. As they condition on the state of the policy, the response is not biased, but cannot be identified where the policy does not vary its action.

\paragraph{Observability of velocity.}
T.~Zhang et al.~\cite{zhang2026frozen} prove that a single-frame latent cannot identify velocity under instantaneous rendering, as observed for LeWorldModel~\cite{lei2026misjudge}, and address this using separate pose and motion codes. Other world models receive past frames and the actions between them~\cite{maes2026lewm,zhou2024dinowm}. We study how visible motion and training data together determine the learned effect.

\section{Origin of the Reversed Action Effect}
\label{sec:theory}

To show how a hidden part of the state can result in the wrong sign, we use a linear model. We split the state into a part $s$ that is contained in the observation (positions) and a part $h$ that is hidden (velocities). The next visible state is given by,
\begin{equation}
s' = A_{ss}\,s + A_{sh}\,h + B_s\,a + \epsilon,
\label{eq:dynamics}
\end{equation}
where $a$ is the action, $A_{ss}$ and $A_{sh}$ are transition matrices, $B_s$ is the true action effect and $\epsilon$ is zero-mean noise that is independent of the state and the action. As the expert acts on both parts, its action is given by,
\begin{equation}
a = K_s\,s + K_h\,h + \sigma\eta,
\label{eq:expert}
\end{equation}
where $K_s$ and $K_h$ are the feedback gains of the expert and $\sigma\eta$ is the added noise, with $\eta \sim \mathcal{N}(0, I)$ independent of $(s, h)$. When the latent of a world model depends on $s$ alone, the model predicts $s'$ from $(s, a)$. As a stand-in for this model, we use the least-squares regression of $s'$ on $(s, a)$.

\subsection{Bias from a hidden state}
\label{sec:theory:bias}

When the expert reacts to the hidden state, the regression attributes a part of the effect of this state to the action, as shown in the middle of Fig.~\ref{fig:teaser}. The action coefficient is given by,
\begin{equation}
\hat{B} = B_s + A_{sh}\,\Sigma_{h|s}\,K_h^{\top}\left(K_h\,\Sigma_{h|s}\,K_h^{\top} + \sigma^2 I\right)^{-1},
\label{eq:ovb}
\end{equation}
where $\Sigma_{h|s}$ is the covariance of the part of the hidden state that a linear regression on the visible state does not explain. Eq.~\eqref{eq:ovb} is the omitted-variable-bias formula~\cite{wooldridge}, where the second term is the bias. This term is only present if the hidden state affects the next frame ($A_{sh}$), is uncertain given the frame ($\Sigma_{h|s}$) and influences the action of the expert ($K_h$). Since $\hat{B}$ is the population optimum, more of the same data do not reduce the bias.

\subsection{Reversed effect in highway driving}
\label{sec:theory:highway}

Consider the longitudinal motion of the ego car over one model step $\Delta$, given by,
\begin{equation}
p' = p + \Delta v + \tfrac{1}{2} b \Delta^2 u, \qquad v' = v + b \Delta u,
\label{eq:integrator}
\end{equation}
where $p$ is position, $v$ is velocity, $u$ is the normalized action and $b$ converts it to acceleration. While $p$ can be obtained from a sharp frame, $v$ is hidden. For a stabilizing expert that slows down when it moves fast, the action is $u = -kv + \sigma\eta$ with a gain $k > 0$. From Eq.~\eqref{eq:ovb}, the learned effect is given by,
\begin{equation}
\hat{\beta} = \tfrac{1}{2} b \Delta^2 - \Delta\,\frac{kV}{k^2 V + \sigma^2},
\label{eq:highway}
\end{equation}
where $V = \mathrm{Var}(v \mid \text{frame})$. We denote the learned effect as a multiple of the true effect by $\alpha = \hat{\beta} / (\tfrac{1}{2} b \Delta^2)$. With expert data alone ($\sigma = 0$), it becomes,
\begin{equation}
\alpha(0) = 1 - \frac{2}{kb\Delta},
\label{eq:alpha0}
\end{equation}
which is negative whenever $kb\Delta < 2$. This is satisfied by every stable expert, since its speed otherwise diverges. Physically, the expert brakes when it is moving fast, and the car still covers a large distance in the next step. For the gap to the car ahead, $v$ is replaced by the closing speed as an approximation (Appendix~\ref{app:derivations}). For our expert, a regression (boosted trees) that estimates how the gap changes with the action, given the positions of all the cars, results in $\alpha(0) = -14.9$ (Table~\ref{tab:datalimit}).

\section{Correcting the Learned Effect}
\label{sec:excitation}

\subsection{Limitation of noise with hidden motion}
\label{sec:theory:excitation}

In steady state, noise on the actions reduces the wrong effect without changing its sign when the motion is hidden. Since the bias term in Eq.~\eqref{eq:highway} depends on $\sigma$, the noise reduces it by the factor $\sigma_*^2 / (\sigma_*^2 + \sigma^2)$, where $\sigma_*^2 = k^2 V$ is the part of the action variance of the expert that is explained by the hidden velocity. However, the noise also changes the velocity of the car, and the expert corrects for this change. The hidden velocity therefore varies more, and the action again carries information about it. For the dynamics in Eq.~\eqref{eq:integrator}, this part grows as $\sigma_*^2(\sigma) = \sigma_{*0}^2 + kb\Delta\,\sigma^2 / (2 - kb\Delta)$, where $\sigma_{*0}^2$ is its value without noise, which results from the traffic, and the learned effect becomes,
\begin{equation}
\alpha(\sigma) = \alpha(0)\,\frac{\sigma_{*0}^2}{\sigma_{*0}^2 + 2\sigma^2 / (2 - kb\Delta)}.
\label{eq:closedloop}
\end{equation}
Once the velocity caused by the noise has reached its steady state, this growth exactly offsets the correction by the noise, such that only the denominator increases, and $\alpha(\sigma)$ has the same sign as $\alpha(0)$ at every level of noise for a linear expert. With more noise, it approaches zero from below. In Sec.~\ref{sec:recorded:noise}, strong noise also corrects the sign for drivers who react slowly during short episodes.

\subsection{Noise with visible motion}
\label{sec:theory:motion}

Once a part of the motion is visible, sufficiently strong noise corrects the sign. With multiple frames, a part of the velocity caused by the noise is no longer hidden. Let $\varphi$ be the share of its variance that remains hidden, which we assume to be constant. The learned effect then becomes,
\begin{equation}
\alpha(\sigma) = \frac{\alpha(0)\,\sigma_{*0}^2 + (1 - \varphi)\,\sigma^2}{\sigma_{*0}^2 + \left(1 + \varphi\,\frac{kb\Delta}{2 - kb\Delta}\right)\sigma^2},
\label{eq:partial}
\end{equation}
where $\alpha(0)$ and $\sigma_{*0}^2$ are now obtained from the motion that remains hidden, and $\varphi = 1$ gives Eq.~\eqref{eq:closedloop}. The sign is correct if $\sigma^2 > -\alpha(0)\,\sigma_{*0}^2 / (1 - \varphi)$.

Without noise, visible motion does not necessarily correct the sign either. For a given observation, the action of a deterministic expert only varies because of the motion that remains hidden. When less motion is hidden, the action varies less by the same factor, such that $\alpha(0)$ remains. If nothing is hidden, the action does not vary, and its effect cannot be identified. The actions therefore have to vary given everything that the model receives, including the previous actions. When only little variation remains, the sign for our nonlinear expert also depends on how accurately the motion is known. On its data, a regression results in 0.5 times the true effect for exact distances in three frames, but $-4.7$ for errors of 0.5\,m, compared to 0.93 and 0.56 with our strongest noise (Appendix~\ref{app:images}).

\subsection{One-step bursts for a single frame}
\label{sec:theory:bursts}

For a model with a single frame, the sign can be corrected using one-step bursts, \ie, noise that only acts for a single step and therefore does not change the velocity to which the expert reacts. At each decision point of an expert episode, we copy the simulator, apply one noisy action in the copy, store only this transition and discard the copy, while the expert continues without noise. As its trajectory is not affected, $V$ remains at its expert level, and the learned effect becomes,
\begin{equation}
\alpha_{\text{burst}} = 1 - \bigl(1 - \alpha(0)\bigr)\,\frac{\sigma_{*0}^2}{\sigma_{*0}^2 + \rho},
\label{eq:burst}
\end{equation}
where $\rho$ is the variance of the executed noise, \ie, after the actions are limited to the range of the car. The sign is correct when $\rho > -\alpha(0)\,\sigma_{*0}^2$, which can be estimated from expert data. For our expert, this is a standard deviation of 0.91\,m/s$^2$, while our highest level has about 1.9\,m/s$^2$ after limiting.

\subsection{Limitation of a single frame over multiple steps}
\label{sec:theory:floor}

With a single frame, little of the effect can be recovered over multiple steps, even when its sign is correct. When a changed acceleration is held, the velocity changes as well, and the true displacement grows with $H^2$ for $H$ steps. A latent without velocity cannot represent this change, and adds the same displacement at every step in the linear model. Therefore, only $\alpha / H$ of the true effect is recovered at $H$ steps, which is at most 0.2 at $H = 5$ for $\alpha \le 1$. If two previous actions are also given, which partly reveal how the velocity has changed, up to 0.76 can be recovered at $H = 5$. We use the linear model only for signs and trends, and give the derivations in Appendix~\ref{app:derivations}.

\section{Experiments in a Simulator}
\label{sec:setup}

We first use a simulator, where the outcome of any action can be computed exactly (Appendix~\ref{app:implementation}).

\subsection{Expert and training data}
\label{sec:setup:sim}

We use the simulator highway-env~\cite{leurent2018highwayenv} with dense traffic on four lanes, and a rule-based driver (IDM/MOBIL)~\cite{treiber2000congested,kesting2007mobil} as the expert. Each step of the model covers 0.5\,s, for which it receives the mean executed acceleration and steering. Each model is trained on 100k transitions.

For data with noise, we add independent zero-mean Gaussian noise to the actions of the expert at each step, with a standard deviation of 0.11, 0.43, 0.86 or 2.14\,m/s$^2$. One-step bursts are collected from expert-only episodes (Sec.~\ref{sec:theory:bursts}). Unless stated otherwise, noise and bursts refer to the highest level, at which up to 8.4\% of the actions exceed the limits of the car and few episodes end early.

\subsection{World models and observations}
\label{sec:setup:model}

We use LeWorldModel~\cite{maes2026lewm}, where an encoder maps a frame to a latent, and a predictor estimates the latent of the next frame from the current latent and the action. By default, this latent model receives a single frame, which shows the cars at one instant. To study whether our results depend on the type of the model, we also train an image model, which generates the next image using flow matching~\cite{lipman2023flow}. Its gap is measured directly in the generated images (Appendix~\ref{app:images}).

To show the motion of the cars, the models receive three frames, namely the current frame and two past frames that are 0.5 and 1.0\,s old. We train them with and without the two actions executed between these frames, which we refer to as the previous actions. As the gap cannot be read reliably when the encoder of LeWorldModel is trained together with such a predictor (Appendix~\ref{app:motion}), we train the predictor on the frozen encoder of the model with a single frame.
\label{sec:setup:sensors}

We train 105 main models (3 to 8 seeds per setting), including other sensors (Appendix~\ref{app:sensors}). In Table~\ref{tab:effect}, models with three frames and image models (5 seeds) were added after the main results. We report 95\% $t$-intervals, and $p$ values from one-sided paired $t$-tests with Holm's correction (Appendix~\ref{app:tests}).

\subsection{Evaluation of the learned effect}
\label{sec:setup:eval}

The gap to the car ahead is read from the latent using a linear probe, which is fit on held-out expert frames and then frozen. From 300 states of held-out expert episodes per seed, we simulate the executed action, which is held, and 24 alternatives that change the acceleration by up to 1\,m/s$^2$ and the steering slightly. The model predicts the same rollouts from the latent of the state.

The learned effect of an alternative is the resulting change in the gap in the prediction, and the true effect is the change in the simulator. We report the learned effect as a multiple of the true effect, the action-effect ratio (AER), which is obtained as the least-squares slope through the origin over all states and alternatives, similar to the coefficients of Donaghy~\cite{donaghy2026reactive} for the effect on other agents. It corresponds to $\alpha$ in Sec.~\ref{sec:theory:highway}, and refers to one step (0.5\,s) unless five steps (2.5\,s) are stated.

A probe that does not read the gap accurately also results in a low value. Therefore, we also apply the probe to the latents of the real frames after each alternative, for which an accurate probe results in 1, and refer to this value as the probe ceiling. We only interpret results with a mean ceiling of at least 0.5 at one step and 0.7 at five steps, as for all probes in Table~\ref{tab:effect}.

\subsection{Results}
\label{sec:results:sign}

\begin{table}[!t]
\centering
\caption{Learned effect of the action on the gap in the simulator, as a multiple of the true effect (AER, mean $\pm$ 95\% interval over seeds). An AER of 1 matches the true effect, and 0 means no effect on average. Red shows the wrong sign and blue the correct one. ``Actions'' refers to the previous actions. Noise and bursts have a standard deviation of 2.14\,m/s$^2$. Further results are given in Table~\ref{tab:alleffects}.}
\label{tab:effect}
\footnotesize
\medmuskip=1mu
\setlength{\tabcolsep}{2.9pt}
\renewcommand{\arraystretch}{1.0}
\begin{tabular}{@{}lcccccc}
\toprule
 & \multicolumn{2}{c}{Single frame} & \multicolumn{2}{c}{Three frames} & \multicolumn{2}{c}{Three frames + actions} \\
\cmidrule(lr){2-3} \cmidrule(lr){4-5} \cmidrule(l){6-7}
Training data & 1 step & 5 steps & 1 step & 5 steps & 1 step & 5 steps \\
\midrule
\multicolumn{7}{@{}l}{\emph{Latent model (LeWorldModel)}} \\
Expert only & \cellcolor{wrongsign}$-14.2\rightpad \pm 3.1\rightpad$ & \cellcolor{wrongsign}$-2.40 \pm 0.37$ & \cellcolor{wrongsign}$-10.3\rightpad \pm 1.5\rightpad$ & \cellcolor{wrongsign}$-2.24 \pm 0.26$ & \cellcolor{wrongsign}$-13.6\rightpad \pm 2.2\rightpad$ & \cellcolor{wrongsign}$-2.49 \pm 0.33$ \\
+ noise & \cellcolor{wrongsign}$\leftpad-0.17 \pm 0.05$ & \cellcolor{wrongsign}$-0.03 \pm 0.01$ & \cellcolor{rightsign}$\leftpad+0.37 \pm 0.13$ & \cellcolor{rightsign}$+0.17 \pm 0.03$ & \cellcolor{rightsign}$\leftpad+0.58 \pm 0.13$ & \cellcolor{rightsign}$+0.62 \pm 0.04$ \\
+ bursts & \cellcolor{rightsign}$\leftpad+0.40 \pm 0.13$ & \cellcolor{rightsign}$+0.11 \pm 0.01$ & \cellcolor{rightsign}$\leftpad+0.80 \pm 0.11$ & \cellcolor{rightsign}$+0.29 \pm 0.02$ & \cellcolor{rightsign}$\leftpad+0.90 \pm 0.08$ & \cellcolor{wrongsign}$-0.27 \pm 0.17$ \\
\addlinespace[4pt]
\multicolumn{7}{@{}l}{\emph{Image model}} \\
Expert only & \cellcolor{wrongsign}$-17.5\rightpad \pm 1.2\rightpad$ & \cellcolor{wrongsign}$-2.99 \pm 0.21$ & \cellcolor{rightsign}$\leftpad+0.83 \pm 0.11$ & \cellcolor{rightsign}$+0.68 \pm 0.08$ & \cellcolor{rightsign}$\leftpad+0.87 \pm 0.16$ & \cellcolor{rightsign}$+0.83 \pm 0.12$ \\
+ noise & \cellcolor{wrongsign}$\leftpad-0.08 \pm 0.03$ & \cellcolor{wrongsign}$-0.02 \pm 0.01$ & \cellcolor{rightsign}$\leftpad+0.99 \pm 0.02$ & \cellcolor{rightsign}$+0.78 \pm 0.02$ & \cellcolor{rightsign}$\leftpad+1.05 \pm 0.01$ & \cellcolor{rightsign}$+1.01 \pm 0.00$ \\
+ bursts & \cellcolor{rightsign}$\leftpad+0.88 \pm 0.04$ & \cellcolor{rightsign}$+0.16 \pm 0.01$ & \cellcolor{rightsign}$\leftpad+1.05 \pm 0.01$ & \cellcolor{rightsign}$+0.72 \pm 0.03$ & \cellcolor{rightsign}$\leftpad+1.05 \pm 0.01$ & \cellcolor{rightsign}$+1.00 \pm 0.03$ \\
\bottomrule
\end{tabular}
\end{table}

\begin{figure}[!t]
\centering
\includegraphics[width=\linewidth]{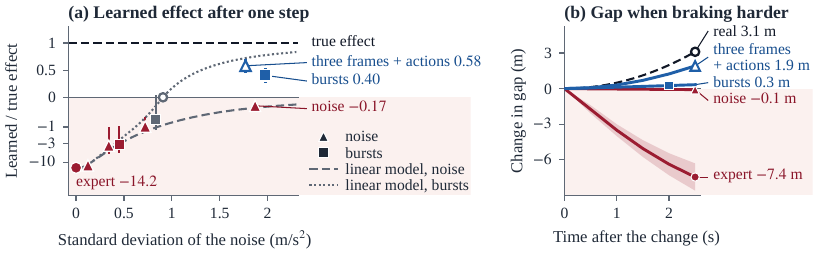}
\caption{Latent models, for a single frame unless stated otherwise (95\% intervals, gray if they include zero). (a) The curves show the linear model of Sec.~\ref{sec:excitation}, and the open circle the level above which bursts correct the sign. The noise is given after limiting the acceleration. The vertical axis is linear above zero and compressed below, and points with similar noise are moved apart. (b) Change in the gap when braking 1\,m/s$^2$ harder, in the simulator (dashed) and as imagined by the models.}
\label{fig:main}
\end{figure}

\paragraph{Expert data.}
The learned effect is reversed with expert data alone. As shown in Table~\ref{tab:effect}, the effect learned from single frames is $-14.2$ times the true effect, close to the $-14.9$ of the regression in Sec.~\ref{sec:theory:highway}. The image model learns a similar effect ($-17.5$) without a probe. When the car brakes 1\,m/s$^2$ harder, the real gap grows by 3.1\,m after five steps, whereas the imagined gap shrinks by 7.4\,m (Fig.~\ref{fig:main}(b)). Neither twice the amount of data ($-15.2$) nor a larger model or a loss that recovers the action reduces the bias (Tables~\ref{tab:baselines} and~\ref{tab:further}). It is also not specific to our step, since the regression remains negative for steps of 0.1 to 2\,s (Appendix~\ref{app:datalimit}).

Visible motion alone does not correct the sign reliably. For the latent model, the effect remains reversed with three frames, with and without the previous actions. As these inputs explain most of the actions of the expert (Appendix~\ref{app:datalimit}), little remains to learn from. In contrast, the image model learns 0.87 times the true effect from the same data. This requires accurate positions and other cars, whose distances also depend on the action, but hardly affect the expert. The effect of the image model is also reversed with a position error of 0.5\,m, which is close to that of the latent model (Appendix~\ref{app:images}), or images of only the car ahead ($-10.7$ and $-8.6$, Table~\ref{tab:cause}).

\paragraph{Noise with a single frame.}
\label{sec:results:noise}
For both types of model, noise reduces the reversed effect without correcting its sign. As shown in Fig.~\ref{fig:main}(a), the learned effect approaches zero as the noise increases, as in the linear model, but remains negative for all 25 latent models trained with or without noise. When the action intended by the expert is also given, such that only the noise remains in the executed action, the sign is correct (0.86, Table~\ref{tab:baselines}). After one step, the sign is also wrong if half of the data is random driving, even with three frames and the previous actions ($-0.31$), or if the actions vary more because the expert reacts more strongly (Table~\ref{tab:alleffects}). Hence, more variation alone is not sufficient.

\paragraph{Noise with visible motion.}
\label{sec:results:motion}
Noise and visible motion together correct the sign for both types of model. With three frames and the previous actions, the latent model learns 0.58 times the true effect after one step and 0.62 after five steps, and the image model learns 1.05 and 1.01, where the effect is positive for all seeds. After one step, the sign is also correct for 87\% and more than 99\% of the single alternatives, respectively (Table~\ref{tab:situations}). The latent model learns 1.08 and 0.80 with an encoder trained without noise (Appendix~\ref{app:replay}). The reversed effect and its correction also hold for image models with 4 and 16 times as many parameters (Table~\ref{tab:imagesize}) and for three other drivers, \ie, a planner, one trained with reinforcement learning, and a human-like one (Table~\ref{tab:drivers}).

The latent model requires the three frames for the correct sign, since the previous actions alone do not correct it (Table~\ref{tab:alleffects}), and the previous actions increase the effect over multiple steps.

\paragraph{One-step bursts.}
\label{sec:results:bursts}
With a single frame, one-step bursts correct the sign. The learned effect is 0.40 times the true effect for the latent model, where it is positive for all 8 seeds, and 0.88 for the image model. The sign remains wrong for all seeds when the bursts vary less than the threshold in Sec.~\ref{sec:theory:bursts} (Fig.~\ref{fig:main}(a)). Both types of model recover little of the effect after five steps (0.11 and 0.16), as in the linear model (Sec.~\ref{sec:theory:floor}).

Bursts result in the highest values after one step for the latent model with three frames. After five steps, however, its sign is wrong again with the previous actions for all 5 seeds, but not that of the image model. In the burst data, the previous actions are always those of the expert, whereas a rollout includes the changed actions from the second step onwards (Appendix~\ref{app:motion}).

\section{Recorded Driving}
\label{sec:recorded}

To study the effect outside the simulator, we use nine datasets of recorded driving on highways and in cities~\cite{schafer2018comma,krajewski2018highd,ngsim2016,ghilotti2026truckdrive,fent2024truckscenes,ghosh2024roadwork,ghosh2026dash2sim,wilson2023argoverse,caesar2019nuscenes,caesar2021nuplan}. These analyses were added after obtaining the results in the simulator (Appendix~\ref{app:logs}). A recording does not show what would have happened after another action. However, the true effect of the acceleration follows from the motion of the car. When its acceleration changes by $\delta$ for a time $T$, its gap changes by $-\tfrac{1}{2}\delta T^2$, if the car ahead does not react.

\subsection{Regression on nine datasets}
\label{sec:recorded:regression}

\begin{figure}[!t]
\centering
\includegraphics[width=\linewidth]{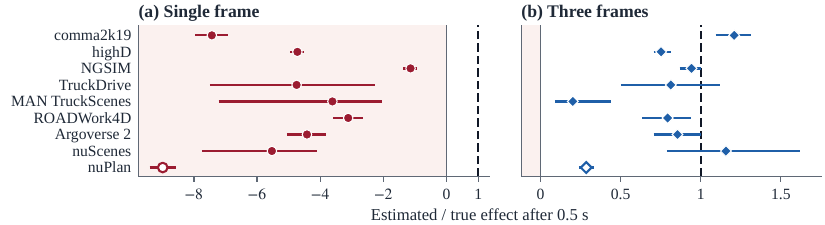}
\caption{Effect of the acceleration on the gap from a regression on (a) one or (b) three frames (0.5\,s apart), as a multiple of the true effect (dashed), with 95\% intervals over drives. The scales differ. For nuPlan (open), only the sign is meaningful, since its positions are smoothed using later frames.}
\label{fig:recorded}
\end{figure}

Given a single frame, the effect is reversed on all nine datasets. As shown in Fig.~\ref{fig:recorded} and Table~\ref{tab:regressions}, a regression that estimates how the gap changes with the acceleration of the car results in $-1.1$ to $-7.4$ times the true effect, excluding nuPlan. Adding the speed of the car itself does not correct the sign. Errors in the recorded positions alone do not explain these values, since they only result in about $-0.5$ in a simulation (Appendix~\ref{app:regression}). Hence, recorded drivers also react to the closing speed.

With three frames, the regression results in a positive effect on all nine datasets, which suggests that recorded actions vary more than those of our expert for the same visible motion. However, errors in the recorded positions can also result in a positive value, since they affect both the gap and the acceleration. This does not apply to comma2k19 (1.21), where the gap is measured by a radar. With the previous actions, its effect is reversed again ($-1.37$), since they explain most of the next action.

\subsection{World models on recorded driving}
\label{sec:recorded:models}

The recordings of highD and NGSIM contain trajectories, which we render as images of the lane of the car, also for the image model. For comma2k19, ROADWork4D and TruckDrive, we use the recorded camera images, which are encoded by a DINOv2 model~\cite{oquab2023dinov2} pretrained on general images and a small network trained to read the gap. These encoders are frozen (Appendix~\ref{app:recordedmodels}).

\begin{table}[!t]
\centering
\caption{Learned effect after one step for world models trained on recorded driving (AER, mean $\pm$ 95\% interval over 5 models). The colors are those of Table~\ref{tab:effect}, or none if the interval includes zero.}
\label{tab:recorded}
\footnotesize
\medmuskip=1mu
\setlength{\tabcolsep}{7pt}
\renewcommand{\arraystretch}{1.0}
\begin{tabular}{@{}lccc}
\toprule
Training data & Single frame & Three frames & Three frames + actions \\
\midrule
\multicolumn{4}{@{}l}{\emph{Recorded driving}} \\
highD & \cellcolor{wrongsign}$\leftpad-6.28 \pm 0.89$ & $\leftpad-0.85 \pm 0.91$ & \cellcolor{wrongsign}$\leftpad-6.14 \pm 1.11$ \\
NGSIM & \cellcolor{wrongsign}$\leftpad-0.97 \pm 0.18$ & \cellcolor{wrongsign}$\leftpad-0.30 \pm 0.17$ & \cellcolor{wrongsign}$\leftpad-0.22 \pm 0.10$ \\
comma2k19 & \cellcolor{wrongsign}$-10.64 \pm 2.67$ & \cellcolor{wrongsign}$-12.93 \pm 2.06$ & \cellcolor{wrongsign}$-14.15 \pm 1.74$ \\
ROADWork4D & \cellcolor{wrongsign}$\leftpad-2.94 \pm 0.31$ & \cellcolor{wrongsign}$\leftpad-2.46 \pm 0.41$ & \cellcolor{wrongsign}$\leftpad-2.57 \pm 0.76$ \\
TruckDrive & \cellcolor{wrongsign}$\leftpad-5.39 \pm 3.62$ & \cellcolor{wrongsign}$\leftpad-4.29 \pm 2.28$ & \cellcolor{wrongsign}$\leftpad-5.21 \pm 1.63$ \\
highD, image model & \cellcolor{wrongsign}$\leftpad-5.70 \pm 0.44$ & \cellcolor{rightsign}$\leftpad+1.21 \pm 0.05$ & \cellcolor{wrongsign}$\leftpad-5.63 \pm 0.59$ \\
NGSIM, image model & \cellcolor{wrongsign}$\leftpad-0.90 \pm 0.09$ & \cellcolor{rightsign}$\leftpad+0.95 \pm 0.04$ & \cellcolor{rightsign}$\leftpad+0.94 \pm 0.03$ \\
\addlinespace[4pt]
\multicolumn{4}{@{}l}{\emph{Replay of recorded driving with added noise of 2.14\,m/s\smash{$^2$}}} \\
highD & \cellcolor{rightsign}$\leftpad+0.36 \pm 0.17$ & \cellcolor{rightsign}$\leftpad+0.79 \pm 0.10$ & \cellcolor{rightsign}$\leftpad+0.86 \pm 0.10$ \\
highD, image model & \cellcolor{rightsign}$\leftpad+0.42 \pm 0.06$ & \cellcolor{rightsign}$\leftpad+0.97 \pm 0.01$ & \cellcolor{rightsign}$\leftpad+0.97 \pm 0.01$ \\
highD in CARLA & \cellcolor{rightsign}$\leftpad+0.69 \pm 0.48$ & \cellcolor{rightsign}$\leftpad+1.06 \pm 0.29$ & \cellcolor{rightsign}$\leftpad+1.08 \pm 0.27$ \\
NGSIM & $\leftpad-0.01 \pm 0.09$ & \cellcolor{rightsign}$\leftpad+0.35 \pm 0.14$ & \cellcolor{rightsign}$\leftpad+0.44 \pm 0.19$ \\
NGSIM, image model & \cellcolor{rightsign}$\leftpad+0.10 \pm 0.03$ & \cellcolor{rightsign}$\leftpad+0.94 \pm 0.01$ & \cellcolor{rightsign}$\leftpad+0.99 \pm 0.03$ \\
\bottomrule
\end{tabular}
\end{table}

As shown in Table~\ref{tab:recorded}, the effect with a single frame is negative for all five datasets, and for comma2k19 also when the encoder is trained end to end without gap labels (Table~\ref{tab:endtoend}). After five steps, the probe ceiling is only sufficient for highD, TruckDrive and close cars on comma2k19, where the effect is reversed as well (Table~\ref{tab:recordedfull}). Unlike in the regression, three frames do not correct the sign for the latent model. A possible reason is that the latents represent the motion less accurately, since the regression is also negative on the gaps read from them (Appendix~\ref{app:recordedmodels}).

The image model learns the correct sign on highD and NGSIM with three frames, but not with a single frame. For highD, we attribute this to the drivers, whose actions vary for the same visible motion, since the effect is reversed for a driver that only reacts to the gap and the closing speed (Table~\ref{tab:highdcause}). The effect on highD is reversed again when the previous actions are also given. Since the accelerations recorded there are smooth, these inputs explain 99\% of the variance of the next action, compared to 17\% on NGSIM, where smoothing them also reverses the effect (Appendix~\ref{app:images}).

\subsection{Correction with noise in replay}
\label{sec:recorded:noise}

To study the correction outside the simulator, we add noise to the accelerations of highD and NGSIM in replay, \ie, we compute the positions of the car again, while the other vehicles keep their motion. The driver reacts to this as the recorded drivers do on average. We also render the trajectories of highD as camera images in CARLA~\cite{dosovitskiy2017carla}. The encoders and the test data remain the same. These experiments were added after those without noise.

\paragraph{Noise with visible motion.} Strong noise and visible motion together also correct the sign for recorded driving. With three frames and the previous actions, the learned effect is 0.86 to 1.08 times the true effect (0.78 to 0.97 after five steps, Table~\ref{tab:recordedfull}), but only 0.44 for the latent model on NGSIM.

\paragraph{Amount of noise.} The latent model requires noise in a large part of the data. Its effect remains reversed in our simulator and on highD with noise in 10\% of the drives, whereas 5\% is sufficient for the image model on highD (Fig.~\ref{fig:noiseshare}). In our simulator, noise of 0.86\,m/s$^2$ in every drive corrects the sign, and is more effective than strong noise in 25\% of the drives. Noise of 0.43\,m/s$^2$ is only sufficient on highD, but not when its trajectories are rendered in CARLA.

\paragraph{Noise with a single frame.} Strong noise also corrects the sign on highD, since the fitted reaction is so slow that episodes end before the steady state assumed in Sec.~\ref{sec:theory:excitation} (Appendix~\ref{app:replay}). This agrees with the image model, whose effect changes from 0.42 to 0.00 on highD and from 0.10 to 0.45 on NGSIM when the fitted reactions are exchanged, while the decrease of the latent model on highD is not significant. However, at most 0.14 of the effect is recovered after five steps.

\section{Discussion and Limitations}
\label{sec:discussion}

Our results suggest that the training data should be collected depending on what the model receives. When it receives the motion, the noise should be sufficiently strong and ideally in all drives instead of a few (Sec.~\ref{sec:recorded:noise}). Without noise, the sign depends on the model, the data and whether the previous actions are given. For a single frame, one-step bursts correct the sign, but require a simulator.

The prediction error on expert driving does not reveal a reversed effect. After one step in our simulator, this error is about four times lower with expert data than with noise, whereas it is higher on drives with noise (Table~\ref{tab:validation}). World models should therefore also be validated with varied actions.

A reversed effect also leads to wrong decisions, but a correct sign is not sufficient for planning. When latent models with three frames and the previous actions are used to keep a gap of 35\,m (Table~\ref{tab:planning}), the first action has the wrong direction in 94\% of 200 starts with expert data, compared to 7\% with noise. However, the model with noise crashes in 47\%, compared to 2.5\% with expert data, where the car falls far behind, and no model keeps the gap better than a car without control, which crashes in 6\%. We attribute this to the encoder, which is inaccurate for short gaps, as they are rare.

Eq.~\eqref{eq:ovb} does not assume driving, and reversed effects are also described for intensive care~\cite{xu2026sign} and simulated carts~\cite{iyer2026testing}. In steady state, the analysis of the noise applies to any linear controller that reacts to a velocity that the model does not observe. In our simulator, the noise of 0.86\,m/s$^2$ that corrects the sign with visible motion hardly increases hard braking or close approaches, whereas our highest level increases hard braking from 0.14\% to 7.6\% of the steps (Appendix~\ref{app:replay}).

However, we do not add noise on a real vehicle, such that our results do not show how much is safe on a road. For recorded driving, the noise is only added in replay, where the reaction of the driver is a linear fit and the camera images are rendered. The simulator has simple rendering, latent models with three frames use a frozen encoder, and without gap labels, end-to-end training on recorded images only succeeded with a pretrained encoder on comma2k19 (Appendix~\ref{app:endtoend}). Since we train all world models ourselves, we cannot conclude whether larger public ones learn this effect.

\section{Conclusion}
\label{sec:conclusion}

In this work, we showed that a world model trained on expert driving can learn a reversed action effect in a simulator and in recorded driving, since the expert reacts to a closing speed that a single frame only partly reveals. Neither noise with a single frame nor visible motion alone corrected the sign reliably. Together with the previous actions, they recovered more than half of the true effect in the simulator for both types of model, and corrected the sign when noise was added to recorded driving in replay. With a single frame, one-step bursts corrected the sign, but recovered little of the effect over multiple steps. Therefore, we recommend collecting data with strong noise on the actions and visible motion, and reporting the action-effect ratio when a world model compares actions.

\begin{ack}
We thank Romala Mishra for helpful discussions and for the initial code of the simulator, including the expert driver, the noise and the bursts. The author received no funding for this work and declares no competing interests.
\end{ack}

{
    \small
    \bibliographystyle{ieeenat_fullname}
    \bibliography{main}
}

\clearpage
\appendix
\suppressfloats[t]
\setlength{\textfloatsep}{12pt plus 2pt minus 2pt}
\setlength{\intextsep}{10pt plus 2pt minus 2pt}
The appendix follows the order of the main text. Appendix~\ref{app:derivations} contains the derivations, and Appendix~\ref{app:datalimit} the effect that a regression obtains from the training data. Appendix~\ref{app:implementation} describes the settings of the simulator and the models. Further results are given in Appendix~\ref{app:full} for the simulator, Appendix~\ref{app:planning} for planning, Appendix~\ref{app:logs} for recorded driving, Appendix~\ref{app:images} for the image model, and Appendix~\ref{app:sensors} for further sensors and training data. Appendix~\ref{app:tests} lists the statistical comparisons in the simulator, except for those of the image model and the other drivers.

\section{Derivations}
\label{app:derivations}

In this section, we derive the results of Secs.~\ref{sec:theory} and~\ref{sec:excitation}. We assume a linear expert without clipping, a stationary process, noise that is drawn independently for each step, and a disturbance $\epsilon$ that is independent of the state and the action. The results for expert data, noise and bursts in the highway case have also been verified using simulations of the linear model.

\paragraph{Bias from a hidden state.} We consider the least-squares regression of $s'$ on $(s, a)$ in the population. By the Frisch--Waugh--Lovell theorem, the coefficient of $a$ remains the same when $s$ is first regressed out of both $s'$ and $a$. Let $\tilde{h}$ be the part of $h$ that is not explained linearly by $s$, with covariance $\Sigma_{h|s}$. From Eqs.~\eqref{eq:dynamics} and~\eqref{eq:expert}, the residuals are given by,
\begin{equation}
\tilde{a} = K_h \tilde{h} + \sigma\eta, \qquad \tilde{s}' = A_{sh}\tilde{h} + B_s \tilde{a} + \epsilon.
\end{equation}
Since $\eta$ and $\epsilon$ are independent of $\tilde{h}$ and of each other, the coefficient is,
\begin{equation}
\hat{B} = \mathbb{E}[\tilde{s}'\tilde{a}^{\top}]\,\mathbb{E}[\tilde{a}\tilde{a}^{\top}]^{-1} = B_s + A_{sh}\,\Sigma_{h|s}\,K_h^{\top}\left(K_h\,\Sigma_{h|s}\,K_h^{\top} + \sigma^2 I\right)^{-1},
\end{equation}
which is Eq.~\eqref{eq:ovb}. If the executed action does not depend on $h$, then $K_h = 0$ and the bias vanishes for any $\sigma > 0$. For jointly Gaussian variables, $\Sigma_{h|s}$ is the conditional covariance. When any function of $s$ can be removed instead of a linear one, as with the boosted trees in Appendix~\ref{app:datalimit}, $\tilde{h}$ is the difference from the conditional mean, and the same result holds with the mean conditional covariance. If the noise $\eta$ were logged, it could also be used as an instrumental variable to recover $B_s$, since it changes the action but does not depend on the hidden state. However, recorded driving does not contain $\eta$, and world models are trained with direct regression.

\paragraph{Highway driving.} From Eq.~\eqref{eq:integrator}, the visible state is $p$ and the hidden state is $v$, with $A_{sh} = \Delta$ and $B_s = \tfrac{1}{2}b\Delta^2$. Substituting $K_h = -k$ and $\Sigma_{h|s} = V$ results in Eq.~\eqref{eq:highway}. For $\sigma = 0$, the variance $V$ cancels and the bias becomes $-\Delta/k$, which gives $\alpha(0) = 1 - 2/(kb\Delta)$ after dividing by $\tfrac{1}{2}b\Delta^2$. Under the expert, the velocity follows $v' = (1 - kb\Delta)\,v$, which is stable only if $0 < kb\Delta < 2$. Therefore, $\alpha(0) < 0$ for every stable expert. 

For the gap to the car ahead, the closing speed $w$ takes the place of $v$, and the learned effect becomes,
\begin{equation}
\alpha(0) = 1 + \frac{2\,\mathrm{Cov}(w, u \mid \text{frame})}{b\Delta\,\mathrm{Var}(u \mid \text{frame})},
\label{eq:gapratio}
\end{equation}
when the acceleration of the car ahead within the step is uncorrelated with $u$ given the frame. This reduces to Eq.~\eqref{eq:alpha0} if the expert reacts to hidden motion only through $w$. As our expert also reacts to the ego speed, Eq.~\eqref{eq:alpha0} is an approximation for the gap, and stability alone does not determine the sign.

\paragraph{Noise with hidden motion.} Let $c = kb\Delta$, and let $\xi$ be the disturbance of the velocity due to the traffic, which is independent of the noise. We assume that the frame does not reveal the part of the velocity that is caused by the noise. With noise, the velocity follows,
\begin{equation}
v' = (1 - c)\,v + b\Delta\sigma\eta + \xi,
\end{equation}
whose stationary variance is $V = V_0 + b^2\Delta^2\sigma^2 / \bigl(c(2 - c)\bigr)$, where $V_0$ is the variance for $\sigma = 0$. Multiplying by $k^2$ gives $\sigma_*^2(\sigma) = \sigma_{*0}^2 + c\,\sigma^2/(2 - c)$. Substituting this into $\alpha = 1 - (2/c)\,\sigma_*^2/(\sigma_*^2 + \sigma^2)$, we get,
\begin{equation}
\alpha(\sigma) = \frac{\sigma_{*0}^2 + \frac{2\sigma^2}{2 - c} - \frac{2}{c}\left(\sigma_{*0}^2 + \frac{c\,\sigma^2}{2 - c}\right)}{\sigma_{*0}^2 + \frac{2\sigma^2}{2 - c}} = \left(1 - \frac{2}{c}\right) \frac{\sigma_{*0}^2}{\sigma_{*0}^2 + \frac{2\sigma^2}{2 - c}},
\end{equation}
which is Eq.~\eqref{eq:closedloop}. The two terms in $\sigma^2$ cancel in the numerator. This means that the contribution of the noise is exactly offset by that of the variance that it adds to the hidden velocity, and the sign cannot change. When the expert also reacts to its position with a gain $k_p$, such that $u = -k_p p - kv + \sigma\eta$, and $g = k_p b\Delta^2$, it is stable if and only if $0 < g < 2c$ and $c < 2$. For large noise, the learned effect then approaches a negative constant instead of zero, given by,
\begin{equation}
\alpha(\infty) = -\frac{g\,(2 - c)}{4c + cg - 2g},
\end{equation}
which is below zero for every stable expert, since $4c - 2g > 0$.

\paragraph{One-step bursts.} Since the noise of a burst is discarded along with the copy of the simulator, the hidden velocity keeps the variance $V_0$, and the bias is $-(2/c)\,\sigma_{*0}^2/(\sigma_{*0}^2 + \rho)$ relative to the true effect. With $2/c = 1 - \alpha(0)$, this gives Eq.~\eqref{eq:burst}, which is positive if and only if $\rho > (2/c - 1)\,\sigma_{*0}^2 = -\alpha(0)\,\sigma_{*0}^2$.

\paragraph{Visible motion.} As in Sec.~\ref{sec:theory:motion}, $\varphi$ is the share of the variance of the velocity caused by the noise that remains hidden. The velocity also varies due to the traffic, and $\sigma_{*0}^2$ is the variance of the action that is caused by the hidden part of this variation. We assume that $\varphi$ is constant, and that the noise does not change how much of the variation due to the traffic is hidden. With multiple frames, this only holds approximately close to the level at which the sign changes. The hidden velocity then contributes $\sigma_*^2(\sigma) = \sigma_{*0}^2 + \varphi\,c\,\sigma^2/(2 - c)$ to the variance of the action. Substituting this into $\alpha = 1 - (2/c)\,\sigma_*^2/(\sigma_*^2 + \sigma^2)$, the terms in $\sigma^2$ in the numerator add up to $(1 - \varphi)\,\sigma^2$, which gives Eq.~\eqref{eq:partial}. For expert data alone, the learned effect is $1 - 2/c$ for any $\sigma_{*0}^2 > 0$, while the action does not vary for a given observation when $\sigma_{*0}^2 = 0$. An action that also varies for reasons unrelated to the motion has the same effect as noise. In practice, noise also makes the ego speed less informative about the speed of the other cars, such that the variance of the hidden motion increases. Therefore, the regression with three frames is lower on noisy data than on burst data (Table~\ref{tab:datalimit}).

\paragraph{Multiple steps.} When the acceleration is changed by $b\,\delta$ and held for $H$ steps, the true displacement is $\tfrac{1}{2}b(H\Delta)^2\delta$. A latent that contains only the position predicts the same change of $\alpha\,\tfrac{1}{2}b\Delta^2\delta$ at every step, since it cannot represent the change in velocity. After $H$ steps, the predicted displacement is therefore $H\alpha\,\tfrac{1}{2}b\Delta^2\delta$, and its ratio to the true displacement is $\alpha/H$. For $\alpha \le 1$, the relative error is $1 - \alpha/H \ge 1 - 1/H$, which is 0.8 at $H = 5$. This assumes a latent without any information on velocity, and a predictor that is trained on single steps. When the two previous actions are also inputs, a predictor can add the displacement that they cause through the velocity. In units of $\tfrac{1}{2}b\Delta^2\delta$, the true displacement in step $n$ is $2n - 1$, and the predicted one is $1 + 2\min(n - 1, 2)$. Over five steps, these add up to 25 and 19, which gives a ratio of 0.76.

\section{Regression on the training data}
\label{app:datalimit}

To separate the information in the training data from the training of a world model, we also estimate the effect directly from the states of the simulator. For each step, we estimate how the gap changes with the executed action, given the quantities that a model could receive. We use boosted trees, \ie, sums of small decision trees that can also fit relations that are not linear. They first predict the action and the change in the gap from the given quantities, for episodes that they were not trained on, and the remaining part of the change in the gap is then regressed on that of the action. The regression uses the training episodes of three seeds, and only steps from the fourth step of an episode onwards with a visible car ahead that remains the same until the end of the step.

As shown in Table~\ref{tab:datalimit}, the sign is wrong for expert-only data with every input. With noise of at least 0.43\,m/s$^2$, it is corrected when the motion is given, for which the past frames are required, while the previous actions alone are not sufficient. The results for independent bursts, whose action does not depend on the state, are close to 1 for all inputs. With a linear regression instead of boosted trees, the sign for expert-only data is also correct when the motion is given without the previous actions (0.60 for the speeds, 1.08 for history and 0.46 for the past frames). Since the reaction of the expert is not linear, we only use the boosted trees here.

\begin{table}[!htb]
\centering
\caption{Effect of the action on the gap after one step, estimated by a regression on the states of the simulator (boosted trees, mean over 3 seeds) and shown as a multiple of the true effect. The speeds are the ego speed and the closing speed, and history contains two past frames at intervals of 0.08\,s. The intended action is the one that the expert commands before the noise is added. The last three columns are the inputs of a predictor with three frames, which are 0.5\,s apart. The last row shows the share of the variance of the action that is explained in expert-only data.}
\label{tab:datalimit}
\footnotesize
\setlength{\tabcolsep}{4pt}
\begin{tabular}{@{}lccccccc@{}}
\toprule
 & & \multicolumn{6}{c}{Single frame and} \\
\cmidrule(l){3-8}
 & Single & & & intended & past & previous & past frames \\
Training data & frame & speeds & history & action & frames & actions & and actions \\
\midrule
Expert only & $-$14.9 & $-$1.92 & $-$3.41 & $-$8.57 & $-$3.87 & $-$9.70 & $-$6.66 \\
\addlinespace[2pt]
Noise, 0.11\,m/s\smash{$^2$} & $-$12.5 & $-$0.21 & $-$0.90 & $-$3.01 & $-$2.33 & $-$8.78 & $-$4.02 \\
Noise, 0.43\,m/s\smash{$^2$} & $-$3.78 & 0.89 & 0.82 & 0.56 & 0.07 & $-$2.85 & 0.23 \\
Noise, 0.86\,m/s\smash{$^2$} & $-$1.22 & 0.97 & 0.95 & 0.88 & 0.52 & $-$1.08 & 0.72 \\
Noise, 2.14\,m/s\smash{$^2$} & $-$0.23 & 0.99 & 0.99 & 0.98 & 0.69 & $-$0.09 & 0.91 \\
\addlinespace[2pt]
Bursts, 0.43\,m/s\smash{$^2$} & $-$3.21 & 0.87 & 0.81 & 0.65 & 0.26 & 0.34 & 0.53 \\
Bursts, 0.86\,m/s\smash{$^2$} & $-$0.30 & 0.97 & 0.95 & 0.91 & 0.78 & 0.81 & 0.87 \\
Bursts, 2.14\,m/s\smash{$^2$} & 0.77 & 0.99 & 0.99 & 0.98 & 0.96 & 0.97 & 0.98 \\
\addlinespace[2pt]
Independent bursts, 2.14\,m/s\smash{$^2$} & 1.01 & 1.00 & 1.00 & 1.00 & 1.00 & 1.00 & 1.00 \\
Random driving only & 1.05 & 1.00 & 1.00 & 1.05 & 1.00 & 1.05 & 1.00 \\
\midrule
Expert's action explained & 49\% & 93\% & 94\% & 95\% & 75\% & 92\% & 92\% \\
\bottomrule
\end{tabular}
\end{table}

\begin{figure}[!htb]
\centering
\includegraphics[width=\linewidth]{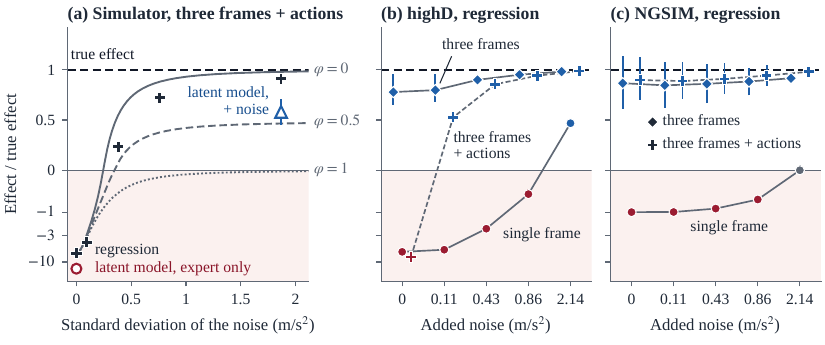}
\caption{Effect of the action on the gap, estimated by a regression for different levels of noise. The regression uses the states of the simulator or the recorded trajectories, and is not a world model. (a) Simulator, with three frames and the previous actions, where the noise is given after limiting the acceleration. The black crosses show the regression (Table~\ref{tab:datalimit}), and the open markers the latent models of Table~\ref{tab:effect} with 95\% intervals. The gray lines show Eq.~\eqref{eq:partial} with $\alpha(0)$ and $\sigma_{*0}^2$ for these inputs, where the numbers on the right are the hidden share $\varphi$. At 0.11\,m/s$^2$, the regression is lower than all three lines. (b, c) Recorded trajectories of highD and NGSIM, where the noise is added in replay (Appendix~\ref{app:replay}), with 95\% intervals over the recordings. The levels of noise are drawn at equal distances, and intervals that are not visible are shorter than their marks. Red shows the wrong sign and blue the correct one, and gray marks have an interval that includes zero. The vertical axis is linear above zero and compressed below.}
\label{fig:regression}
\end{figure}

Fig.~\ref{fig:regression}(a) compares this regression with Eq.~\eqref{eq:partial}. With three frames and the previous actions, expert-only data results in $\alpha(0) = -6.7$ and a remaining variance of the action of 0.009\,m$^2$/s$^4$. If the motion caused by the noise is fully visible ($\varphi = 0$), the sign is then corrected at a standard deviation of 0.25\,m/s$^2$, compared to 0.91\,m/s$^2$ for bursts with a single frame. In agreement with this, the sign of the regression changes between noise of 0.11 and 0.43\,m/s$^2$.

\paragraph{Constants of the linear model.} We obtain $\alpha(0)$ and $\mathrm{Var}(a \mid \text{frame})$ from expert-only data with a single frame (Table~\ref{tab:settings}). This variance takes the place of $\sigma_{*0}^2$ in Eqs.~\eqref{eq:closedloop} and~\eqref{eq:burst}. It also contains a part of 0.008\,m$^2$/s$^4$ that is not explained by the speeds, which is already included in the measured $\alpha(0)$ and reduces the bias in the same way as added noise. The variance $\rho$ is measured as the variance of the action that remains given the frame and the speeds, minus the same quantity for expert-only data. With these constants, the linear model results in $-12.7$, $-3.9$, $-1.2$ and $-0.22$ for the four levels of noise, and in 0.75 for bursts, which is close to the regression in Table~\ref{tab:datalimit}. The constants were first estimated using all states of the expert, which had resulted in a threshold for $\rho$ (Sec.~\ref{sec:theory:bursts}) close to the variance of our bursts. We corrected this after obtaining the main results.

\paragraph{Length of the step.} Our models use a step of 0.5\,s, or 0.6\,s for the camera images of ROADWork4D and TruckDrive, whereas other world models may use shorter ones. According to Eq.~\eqref{eq:alpha0}, a shorter step increases the reversed effect, since the change in the gap due to the hidden closing speed decreases linearly with the step, and that due to the action quadratically. To study whether this also holds for the data, we repeat the regression for other step lengths, using the mean acceleration over each step as the action.

Given a single frame, the effect for expert-only data in the simulator is $-110$, $-14.9$ and $-5.3$ times the true effect for steps of 0.1, 0.5 and 2\,s, respectively. For comparison, Eq.~\eqref{eq:alpha0} results in $-78$ and $-3.0$ for the shortest and the longest step, when its constant is obtained at 0.5\,s. For the recorded drivers of highD, the reversed effect is also smaller for longer steps, with $-16.7$ for 0.2\,s and $-1.6$ for 2\,s. All 95\% intervals are below zero, such that the reversed effect does not depend on our choice of the step.

\section{Implementation details}
\label{app:implementation}

\paragraph{Simulator and expert.} The simulator runs at 50\,Hz with a policy frequency of 10\,Hz, and each episode has a duration of 40\,s. The road has four lanes with 50 traffic vehicles. The actions are the acceleration, in $\pm 5$\,m/s$^2$, and the steering, in $\pm 0.15$\,rad. The surrounding traffic follows IDM~\cite{treiber2000congested}, where the time headway (1.0--2.0\,s) and the desired speed (20--30\,m/s) are drawn separately for each vehicle. The expert uses a time headway of 1.5\,s and a desired speed of 25\,m/s, with its actions clipped to the range of the ego car. Table~\ref{tab:settings} summarizes the measured quantities and settings.

\paragraph{Noise.} The noise on steering is scaled by a factor of 0.6 relative to the longitudinal noise. To set the levels, we first estimated $\sigma_{*0}$ on 200 expert episodes as,
\begin{equation}
\sigma_{*0}^2 = \mathbb{E}\bigl[\mathrm{Var}(a \mid \text{frame})\bigr] - \mathbb{E}\bigl[\mathrm{Var}(a \mid \text{full state})\bigr],
\label{eq:sigmastar}
\end{equation}
using quadratic regressions on the features that are visible in a single frame and on those of the full state, which resulted in 0.43\,m/s$^2$. The levels are $\tfrac{1}{4}$, 1, 2 and 5 times this value. The highest level was determined on 80 episodes, by decreasing the noise from 8 times this value in steps of 0.5 until less than 10\% of the steps were clipped and less than 5\% of the episodes were terminated (8.4\% and 1.25\%). As this first estimate included the initial steps of each episode, which are not part of the training data, we only use it to define the levels, and estimate the constants of the linear model from the training data (Appendix~\ref{app:datalimit}).

The variance $\rho$ of the executed noise is almost the same for noise and bursts at the highest level, such that they mainly differ in the visited states. The action variance of the matched-variance expert, which reacts more strongly to the closing speed (Appendix~\ref{app:baselines}), is within 5\% of that of the 0.43\,m/s$^2$ level over whole episodes, and about 20\% lower on the training transitions, which exclude the first 1.5\,s of each episode.

\begin{table}[!htb]
\centering
\caption{Settings and measured quantities. The settings were fixed before training the reported models. The variance $\rho$ and the constants of the linear model, except for $kb\Delta$, are measured on the training data after obtaining the main results.}
\label{tab:settings}
\footnotesize
\setlength{\tabcolsep}{3pt}
\renewcommand{\arraystretch}{1.08}
\begin{tabular}{@{}lr@{\hspace{1.8em}}lr@{}}
\toprule
\multicolumn{2}{@{}l}{\emph{Traffic and camera}} & \multicolumn{2}{@{}l@{}}{\emph{Noise}} \\
\midrule
Traffic density & 1.5 & Noise levels (m/s\smash{$^2$}) & 0.11, 0.43, 0.86, 2.14 \\
Car ahead visible to every sensor & 73\% & Highest-level $\rho$, noise / bursts & 3.49 / 3.53\,m\smash{$^2$}/s\smash{$^4$} \\
Steps following a car ($<$60\,m) & 69\% & Highest-level clipping, noise / bursts & 8.4\% / 6.3\% \\
Ego position from the rear edge & 20\% & Gain of the matched-variance expert & 0.663\,s$^{-1}$ \\
Spacing of the history frames & 0.08\,s & & \\
Photoelectrons at white & 1{,}000 & & \\
\addlinespace[4pt]
\multicolumn{2}{@{}l}{\emph{Training}} & \multicolumn{2}{@{}l@{}}{\emph{Constants of the linear model}} \\
\midrule
SIGReg weight & 0.03 & $kb\Delta$, response to closing speed & 0.111 \\
Gradient steps & 20{,}000 & $\alpha(0)$ from $kb\Delta$ / regression & $-17.0$ / $-14.9$ \\
Transitions per model & 100{,}000 & $\mathrm{Var}(a \mid \text{frame})$ & 0.055\,m\smash{$^2$}/s\smash{$^4$} \\
 & & Threshold for the bursts, $\rho$ & 0.82\,m\smash{$^2$}/s\smash{$^4$} \\
\bottomrule
\end{tabular}
\end{table}

\paragraph{Datasets.} Each training set is generated once per type of data, level and seed, and consists of 1{,}984 episodes, of which 1{,}325 are used for training and 659 for validation. Each model is trained on 100k transitions drawn from the training episodes. The probes and the test states use 132 and 36 expert episodes, respectively, which are taken from a separate range of episode numbers at the same seed and are not used to train any model. In every setting, the seed determines the initial traffic of the episodes, the initialization of the model and the test states. Therefore, models with the same seed are compared in pairs.

Our main results use the sharp sensor, \ie, frames without motion blur, and the other sensors are described in Appendix~\ref{app:sensors}. Of the 105 main models, 36 each are trained with the sharp and the history sensor, using 8 seeds for expert-only data and for noise and bursts at the highest level, and 3 seeds for the lower levels of noise and the matched variance. The other settings use 3 seeds, where 15 models use the 40\,ms exposure, which is combined with expert-only data and each level of noise. The shuffled streaks, the 100\,ms exposure and the models that are trained on three frames together with their encoder have 6 models each, since they are only combined with expert-only data and the highest level of noise.

\paragraph{Rendering.} The frames have a size of $512 \times 32$\,px and show 85\,m of the road, with a resolution of 6\,px/m along the road and 2\,px/m across it. The camera is centered on the carriageway and placed based on the position of the ego car at the start of the window. The encoder always receives three channels, which contain either the three history frames in time order or one single-frame image repeated. The images are rendered in linear intensity at $4\times$ resolution with at least 32 sub-frames per exposure, followed by Poisson--Gaussian noise (with 2 electrons of read noise), gamma correction and quantization to 8 bits.

\paragraph{World model.} The encoder is a ViT-tiny with a patch size of 8 and an embedding size of 192, which results in 256 tokens for each frame, and the predictor has a depth of 6 and 16 attention heads. The action is given by the mean executed acceleration and steering over one step in physical units without any normalization by the dataset, which ensures that the same physical action gives the same input in every setting. The training of the main models is deterministic, and a preliminary run of 2{,}000 steps resulted in bitwise-equal weights on two different GPUs. We use a constant learning rate, a weight decay of $10^{-3}$ and gradient clipping at a norm of 1.

To prevent a collapse, where all images result in the same latent, LeWorldModel uses the loss term SIGReg~\cite{maes2026lewm}. We chose its weight from $\{0.03, 0.1, 0.3\}$ on expert-only data. On this data, a weight of 0.03 resulted in the highest held-out gap $R^2$ (0.80, compared to 0.68 for 0.1), while 0.3 led to a collapse. All models are trained for 20k steps, which is the first checkpoint, in steps of 10k, at which the five-step probe ceiling for the gap passes 0.70 for both preliminary runs with sharp frames (0.82 and 0.73).

\paragraph{Probes and test states.} The ridge regression probes estimate six standardized targets from the projected latent of the encoder, namely the gap to the car ahead, closing speed, speed of the car ahead, lateral offset, heading and ego speed. They are fit on 5{,}000 held-out observations of the expert. The ridge penalty is chosen by 5-fold cross-validation grouped by episode, and the probe data are shared by all models with the same seed.

\begin{figure}[!htb]
\centering
\includegraphics[width=\linewidth]{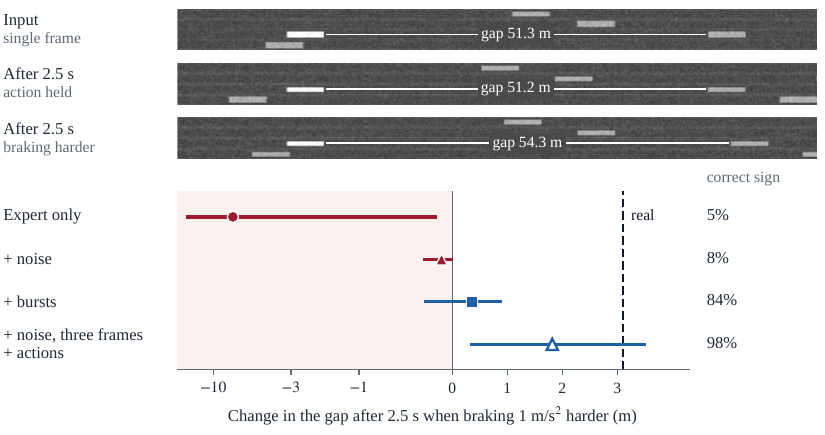}
\caption{One scene, and the imagined change in the gap for all scenes. Top: the input frame, and the frames of the simulator after 2.5\,s when the executed action is held and when braking 1\,m/s$^2$ harder. The frames are aligned at the ego car (white), and the scene is the one with the median gap among those of the first seed. The models predict latents instead of images, and the imagined gap is read out by the probe. Bottom: median and range from the 5th to the 95th percentile over 1{,}345 scenes of five seeds, and the share of scenes in which the imagined change has the correct sign. Red shows a median with the wrong sign and blue with the correct one. The real change is 3.1\,m in each of them (dashed line). The axis is linear above zero and compressed below. One further scene is not included, since its reference already brakes at the limit.}
\label{fig:scene}
\end{figure}

As test states, we use 300 states per seed in which the car ahead is visible to every sensor. At each of them, the simulator is restored without the expert, and the executed action is held as the reference. The 24 alternatives combine acceleration offsets of $\{-1, -0.5, 0, 0.5, 1\}$\,m/s$^2$ with steering offsets of up to $\pm 0.01$\,rad in the first step. Alternatives in which the ego car leaves its lane, another car cuts in or the car ahead leaves the frame are excluded, which removes 3\% and 9\% of the alternatives at 1 and 5 steps, respectively. We also computed the effect at 10 steps, which has the same sign as at five steps with a single frame, but do not interpret it, since the mean probe ceilings are only 0.58 to 0.67 and we had not set a limit for them. Fig.~\ref{fig:scene} shows one of the scenes, along with the changes that the models imagine in all of them.

\paragraph{Further and preliminary models.} In addition to the 105 main models, we train 51 models with 3 seeds per setting on further sensors and training data, which were also planned before training (Appendix~\ref{app:sensors}). The traffic density, noise levels, SIGReg weight, number of training steps and gap probe were chosen using preliminary runs on separate seeds, which are not used by any of the reported models. For example, the car ahead was visible to every sensor in only 16\% of the frames at a density of 1, compared to 73\% at 1.5. All of these choices were made before training the reported models, and none of them was based on the AER of a trained model.

\paragraph{Compute.} All models are trained on NVIDIA RTX PRO 5000 GPUs with 48\,GB of memory, using a single GPU for each model. With a single frame, a model requires about 7\,GB, and the 20k steps take 26 minutes for the median model and at most 35 minutes. The 6 models that are trained on three frames together with their encoder require about 12.5\,GB and 51 minutes. This results in 51 GPU-hours for the 105 models. Simulating their 71{,}424 training and validation episodes requires about 450 CPU core-hours. The further models in the simulator, together with the predictors with noise in a part of the drives, require about 181 additional GPU-hours, the other encoders and predictors for recorded driving about 55, and the image models about 372. The encoders that are trained end to end on recorded driving require about 327, most of which is for the comparison of settings. These runs partly used GPUs shared with other jobs. The preliminary runs require at least 33 GPU-hours.

\paragraph{Code, models and data.} Our code (\href{https://github.com/jewelben/reversed-action-effects}{\nolinkurl{github.com/jewelben/reversed-action-effects}}) covers the simulator, the training and evaluation of both types of model, planning, the regression on five of the nine recorded datasets, and the world models on highD. To allow others to measure the effect that their own world model has learned, we also provide a tool (\href{https://github.com/jewelben/DriveEffect}{\nolinkurl{github.com/jewelben/DriveEffect}}). The training images of three seeds for expert-only data and noise, the test states, and the 66 models of Table~\ref{tab:effect} that are trained on these two types of data are available at \href{https://huggingface.co/datasets/jewelben/DriveEffect}{\nolinkurl{huggingface.co/datasets/jewelben/DriveEffect}}. The models that are trained with bursts are not included, but can be trained with the code. The code and the tool are released under the MIT license, and the models and data under CC BY-NC 4.0, where the terms of use have to be accepted before the download.

\paragraph{Licenses.} The simulator highway-env~\cite{leurent2018highwayenv} (commit \texttt{f38d8aa}) and the code of LeWorldModel~\cite{maes2026lewm} and TI-JEPA~\cite{zhang2026frozen} are released under the MIT license, and DINOv2~\cite{oquab2023dinov2} under the Apache 2.0 license. The code of CARLA~\cite{dosovitskiy2017carla} is released under the MIT license, and its assets under CC BY. Of the datasets, comma2k19~\cite{schafer2018comma} is released under the MIT license, NGSIM~\cite{ngsim2016} under CC BY-SA 3.0, ROADWork~\cite{ghosh2024roadwork} and ROADWork4D~\cite{ghosh2026dash2sim} under ODC-By 1.0, and MAN TruckScenes~\cite{fent2024truckscenes}, Argoverse 2~\cite{wilson2023argoverse}, nuScenes~\cite{caesar2019nuscenes} and nuPlan~\cite{caesar2021nuplan} under CC BY-NC-SA 4.0. TruckDrive~\cite{ghilotti2026truckdrive} is provided by Torc Robotics, Inc., available at \href{https://torc-ai.github.io/TruckDrive}{\nolinkurl{torc-ai.github.io/TruckDrive}}, and used under the Torc Robotics Non-Commercial License v1.0. The terms of highD~\cite{krajewski2018highd} allow non-commercial research and do not allow the data to be distributed. Therefore, we only report aggregate results on highD. None of the creators of these datasets is associated with this work or endorses it.

\section{Further results in the simulator}
\label{app:full}

This section contains the results in the simulator that are not part of Table~\ref{tab:effect}. The lower levels of noise, the matched variance with a single frame, and the models that are trained on three frames together with their encoder belong to the main experiments, while all others were added after obtaining the main results. Their comparisons and the limits for the probe ceiling were fixed before training the corresponding models, where the limit at five steps was fixed along with the models that receive speeds, and the limit at one step along with those that receive three frames. All models use sharp frames and, unless stated otherwise, the settings of the main models. For the single-frame models with expert data, noise and bursts in Table~\ref{tab:effect}, the mean ceilings are 0.92, 0.70 and 0.79 at one step and 0.78, 0.79 and 0.86 at five steps, which are all above our limits. Those of the models with three frames differ by at most 0.02.

\begin{table}[!htb]
\centering
\caption{Learned effect as a multiple of the true effect (AER, mean $\pm$ 95\% interval over seeds) for the models that are not part of Table~\ref{tab:effect}. Red shows the wrong sign and blue the correct one, without color if the interval includes zero. Values in gray are not interpreted, since the probe cannot read the true effect accurately enough at this step (mean probe ceiling below 0.5 at one step or 0.7 at five steps).}
\label{tab:alleffects}
\footnotesize
\medmuskip=1mu
\setlength{\tabcolsep}{4.5pt}
\begin{tabular}{@{}lccccc}
\toprule
 & & \multicolumn{2}{c}{1 step} & \multicolumn{2}{c}{5 steps} \\
\cmidrule(lr){3-4} \cmidrule(l){5-6}
Training data & Seeds & Ceiling & AER & Ceiling & AER \\
\midrule
\multicolumn{6}{@{}l}{\emph{Single frame}} \\
Noise, 0.11\,m/s\smash{$^2$} & 3 & 0.88 & \cellcolor{wrongsign}$-12.1\rightpad \pm 2.8\rightpad$ & 0.69 & \textcolor{probefail}{$-2.18 \pm 0.16$} \\
Noise, 0.43\,m/s\smash{$^2$} & 3 & 0.91 & \cellcolor{wrongsign}$\leftpad-3.41 \pm 2.40$ & 0.79 & \cellcolor{wrongsign}$-0.62 \pm 0.33$ \\
Noise, 0.86\,m/s\smash{$^2$} & 3 & 0.79 & \cellcolor{wrongsign}$\leftpad-0.97 \pm 0.47$ & 0.79 & \cellcolor{wrongsign}$-0.17 \pm 0.07$ \\
Matched variance & 3 & 0.80 & \cellcolor{wrongsign}$\leftpad-4.48 \pm 4.20$ & 0.70 & \cellcolor{wrongsign}$-0.90 \pm 0.63$ \\
Independent bursts, 2.14\,m/s\smash{$^2$} & 5 & 0.65 & \cellcolor{rightsign}$\leftpad+0.65 \pm 0.41$ & 0.72 & \cellcolor{rightsign}$+0.13 \pm 0.03$ \\
Half random driving & 5 & 0.65 & \cellcolor{wrongsign}$\leftpad-3.78 \pm 0.74$ & 0.88 & \cellcolor{wrongsign}$-0.53 \pm 0.12$ \\
Bursts, 10k training steps & 5 & 0.73 & \cellcolor{rightsign}$\leftpad+0.30 \pm 0.19$ & 0.81 & \cellcolor{rightsign}$+0.08 \pm 0.06$ \\
\addlinespace[4pt]
\multicolumn{6}{@{}l}{\emph{Single frame and speeds}} \\
Expert only & 5 & 0.81 & \cellcolor{wrongsign}$\leftpad-4.55 \pm 4.32$ & 0.66 & \textcolor{probefail}{$-0.28 \pm 0.55$} \\
Noise, 2.14\,m/s\smash{$^2$} & 5 & 0.72 & \cellcolor{rightsign}$\leftpad+0.50 \pm 0.15$ & 0.75 & \cellcolor{rightsign}$+0.59 \pm 0.16$ \\
Bursts, 2.14\,m/s\smash{$^2$} & 5 & 0.61 & \cellcolor{rightsign}$\leftpad+0.59 \pm 0.43$ & 0.69 & \textcolor{probefail}{$+0.57 \pm 0.08$} \\
Independent bursts, 2.14\,m/s\smash{$^2$} & 5 & 0.64 & $\leftpad+0.39 \pm 0.45$ & 0.72 & \cellcolor{rightsign}$+0.51 \pm 0.18$ \\
\addlinespace[4pt]
\multicolumn{6}{@{}l}{\emph{New predictor on a frozen encoder, single frame}} \\
Expert only & 5 & 0.92 & \cellcolor{wrongsign}$-17.3\rightpad \pm 2.3\rightpad$ & 0.79 & \cellcolor{wrongsign}$-2.77 \pm 0.16$ \\
Noise, 2.14\,m/s\smash{$^2$} & 5 & 0.70 & \cellcolor{wrongsign}$\leftpad-0.20 \pm 0.12$ & 0.80 & \cellcolor{wrongsign}$-0.02 \pm 0.01$ \\
Bursts, 2.14\,m/s\smash{$^2$} & 5 & 0.81 & \cellcolor{rightsign}$\leftpad+0.37 \pm 0.22$ & 0.85 & \cellcolor{rightsign}$+0.12 \pm 0.01$ \\
\addlinespace[4pt]
\multicolumn{6}{@{}l}{\emph{New predictor on a frozen encoder, three frames}} \\
Matched variance & 5 & 0.85 & \cellcolor{wrongsign}$\leftpad-2.03 \pm 0.45$ & 0.72 & \cellcolor{wrongsign}$-0.59 \pm 0.11$ \\
Half random driving & 5 & 0.65 & $\leftpad-0.19 \pm 0.36$ & 0.88 & \cellcolor{rightsign}$+0.11 \pm 0.07$ \\
\addlinespace[4pt]
\multicolumn{6}{@{}l}{\emph{New predictor on a frozen encoder, three frames and previous actions}} \\
Matched variance & 5 & 0.85 & \cellcolor{wrongsign}$\leftpad-1.14 \pm 1.10$ & 0.72 & \cellcolor{wrongsign}$-0.62 \pm 0.14$ \\
Half random driving & 5 & 0.65 & \cellcolor{wrongsign}$\leftpad-0.31 \pm 0.22$ & 0.88 & \cellcolor{rightsign}$+0.24 \pm 0.13$ \\
\addlinespace[4pt]
\multicolumn{6}{@{}l}{\emph{New predictor on a frozen encoder, previous actions without past frames}} \\
Noise, 2.14\,m/s\smash{$^2$} & 5 & 0.70 & $\leftpad-0.05 \pm 0.24$ & 0.80 & \cellcolor{rightsign}$+0.14 \pm 0.04$ \\
Bursts, 2.14\,m/s\smash{$^2$} & 5 & 0.81 & \cellcolor{rightsign}$\leftpad+0.95 \pm 0.25$ & 0.85 & \cellcolor{wrongsign}$-1.28 \pm 0.12$ \\
\addlinespace[4pt]
\multicolumn{6}{@{}l}{\emph{Encoder and predictor trained together, three frames}} \\
Expert only & 3 & 0.59 & $\leftpad-1.89 \pm 1.94$ & 0.50 & \textcolor{probefail}{$-0.66 \pm 0.58$} \\
Noise, 2.14\,m/s\smash{$^2$} & 3 & 0.41 & \textcolor{probefail}{$\leftpad-0.04 \pm 0.57$} & 0.50 & \textcolor{probefail}{$+0.23 \pm 0.06$} \\
\addlinespace[4pt]
\multicolumn{6}{@{}l}{\emph{highD, first attempt with all lanes (Appendix~\ref{app:recordedmodels})}} \\
Single frame & 5 & 0.35 & \textcolor{probefail}{$\leftpad-1.84 \pm 1.80$} & 0.34 & \textcolor{probefail}{$-0.59 \pm 0.34$} \\
Single frame and speeds & 5 & 0.39 & \textcolor{probefail}{$\leftpad-3.02 \pm 3.62$} & 0.38 & \textcolor{probefail}{$-0.33 \pm 0.34$} \\
\bottomrule
\end{tabular}
\end{table}

\subsection{Models with a single frame}
\label{app:baselines}

\begin{figure}[!htb]
\centering
\includegraphics[width=\linewidth]{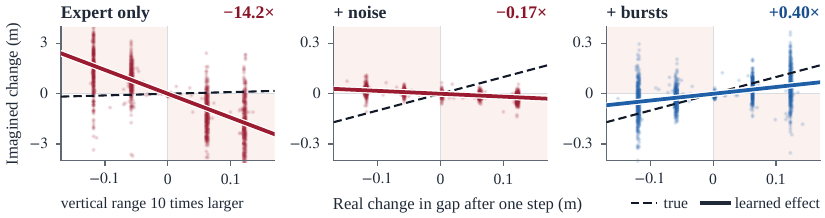}
\caption{Imagined and real change in the gap one step after the action is changed, for latent models with a single frame. Each point is one alternative, sampled from all 8 seeds. The lines show the true (dashed) and the mean learned effect (solid), and the shaded areas the wrong sign. The range of the left panel is ten times larger, with 3\% of its points outside.}
\label{fig:scatter}
\end{figure}

\paragraph{Individual alternatives and situations.} Since the AER is an average over all test states, it could hide situations in which the sign differs. We therefore also consider individual alternatives and groups of states, as shown in Fig.~\ref{fig:scatter} and Table~\ref{tab:situations}, which was added after obtaining the main results. For latent models with a single frame, most of the alternatives have the wrong sign after one step with expert data alone and with noise at the highest level, whereas most have the correct one with bursts. With noise, three frames and the previous actions, most are correct for both types of model. When we divide the states into thirds by the gap or by the closing speed, the sign of the effect is the same in all of them for every setting. Only for the latent models with a single frame that are trained with bursts, the interval includes zero at large gaps after one step ($0.19 \pm 0.21$). All settings with the wrong sign also have a larger error than a model that ignores the action.

\begin{table}[!htb]
\centering
\caption{Individual alternatives and situations in the simulator for the settings of Table~\ref{tab:effect} (mean over seeds). The correct sign refers to the share of alternatives with another acceleration for which the imagined change in the gap has the correct sign, and the error is the mean absolute difference from the real change. A model that ignores the action has an error of 0.09\,m after one step and 2.32\,m after five steps. The lowest and the highest AER are those among six groups of states, the thirds by the gap (separated at 45 and 52\,m) and by the closing speed (at $-0.1$ and 0.5\,m/s). Large gaps after five steps are left out for the latent models with expert data alone and for noise with a single frame, since the probe ceiling is below 0.7. The colors are those of Table~\ref{tab:alleffects}.}
\label{tab:situations}
\footnotesize
\medmuskip=1mu
\setlength{\tabcolsep}{2.7pt}
\begin{tabular}{@{}lrrrrrrrr}
\toprule
 & \multicolumn{4}{c}{1 step} & \multicolumn{4}{c}{5 steps} \\
\cmidrule(lr){2-5} \cmidrule(l){6-9}
 & Correct & Error & Lowest & Highest & Correct & Error & Lowest & Highest \\
Training data and input & sign (\%) & (m) & AER & AER & sign (\%) & (m) & AER & AER \\
\midrule
\multicolumn{9}{@{}l}{\emph{Latent model (LeWorldModel)}} \\
Expert only, single frame & 12 & 1.60 & \cellcolor{wrongsign}$-18.23$ & \cellcolor{wrongsign}$-11.07$ & 7 & 8.22 & \cellcolor{wrongsign}$-2.70$ & \cellcolor{wrongsign}$-2.22$ \\
Expert only, three frames & 6 & 1.03 & \cellcolor{wrongsign}$-12.52$ & \cellcolor{wrongsign}$-8.76$ & 3 & 7.61 & \cellcolor{wrongsign}$-2.53$ & \cellcolor{wrongsign}$-1.96$ \\
Expert only, three frames and actions & 3 & 1.33 & \cellcolor{wrongsign}$-16.02$ & \cellcolor{wrongsign}$-11.69$ & 2 & 8.24 & \cellcolor{wrongsign}$-2.81$ & \cellcolor{wrongsign}$-2.16$ \\
Noise, single frame & 17 & 0.11 & \cellcolor{wrongsign}$-0.20$ & \cellcolor{wrongsign}$-0.15$ & 9 & 2.39 & \cellcolor{wrongsign}$-0.03$ & \cellcolor{wrongsign}$-0.03$ \\
Noise, three frames & 73 & 0.07 & \cellcolor{rightsign}$+0.27$ & \cellcolor{rightsign}$+0.47$ & 93 & 1.94 & \cellcolor{rightsign}$+0.15$ & \cellcolor{rightsign}$+0.20$ \\
Noise, three frames and actions & 87 & 0.05 & \cellcolor{rightsign}$+0.44$ & \cellcolor{rightsign}$+0.74$ & 98 & 0.97 & \cellcolor{rightsign}$+0.55$ & \cellcolor{rightsign}$+0.73$ \\
Bursts, single frame & 68 & 0.08 & $+0.19$ & \cellcolor{rightsign}$+0.68$ & 83 & 2.08 & \cellcolor{rightsign}$+0.07$ & \cellcolor{rightsign}$+0.15$ \\
Bursts, three frames & 83 & 0.06 & \cellcolor{rightsign}$+0.51$ & \cellcolor{rightsign}$+1.03$ & 94 & 1.66 & \cellcolor{rightsign}$+0.22$ & \cellcolor{rightsign}$+0.34$ \\
Bursts, three frames and actions & 85 & 0.06 & \cellcolor{rightsign}$+0.60$ & \cellcolor{rightsign}$+1.13$ & 23 & 2.97 & \cellcolor{wrongsign}$-0.33$ & \cellcolor{wrongsign}$-0.19$ \\
\addlinespace[4pt]
\multicolumn{9}{@{}l}{\emph{Image model}} \\
Expert only, single frame & 0.6 & 1.71 & \cellcolor{wrongsign}$-19.21$ & \cellcolor{wrongsign}$-15.10$ & 0.4 & 9.50 & \cellcolor{wrongsign}$-3.27$ & \cellcolor{wrongsign}$-2.64$ \\
Expert only, three frames & 90 & 0.05 & \cellcolor{rightsign}$+0.71$ & \cellcolor{rightsign}$+1.03$ & 97 & 0.80 & \cellcolor{rightsign}$+0.62$ & \cellcolor{rightsign}$+0.76$ \\
Expert only, three frames and actions & 96 & 0.03 & \cellcolor{rightsign}$+0.84$ & \cellcolor{rightsign}$+0.93$ & 98 & 0.52 & \cellcolor{rightsign}$+0.81$ & \cellcolor{rightsign}$+0.87$ \\
Noise, single frame & 32 & 0.10 & \cellcolor{wrongsign}$-0.09$ & \cellcolor{wrongsign}$-0.05$ & 41 & 2.38 & \cellcolor{wrongsign}$-0.02$ & \cellcolor{wrongsign}$-0.02$ \\
Noise, three frames & 99.7 & 0.03 & \cellcolor{rightsign}$+0.97$ & \cellcolor{rightsign}$+1.00$ & 99.7 & 0.66 & \cellcolor{rightsign}$+0.77$ & \cellcolor{rightsign}$+0.80$ \\
Noise, three frames and actions & 99.8 & 0.02 & \cellcolor{rightsign}$+1.04$ & \cellcolor{rightsign}$+1.06$ & 99.9 & 0.15 & \cellcolor{rightsign}$+1.01$ & \cellcolor{rightsign}$+1.01$ \\
Bursts, single frame & 96 & 0.05 & \cellcolor{rightsign}$+0.85$ & \cellcolor{rightsign}$+0.91$ & 81 & 1.96 & \cellcolor{rightsign}$+0.15$ & \cellcolor{rightsign}$+0.17$ \\
Bursts, three frames & 99.9 & 0.02 & \cellcolor{rightsign}$+1.04$ & \cellcolor{rightsign}$+1.05$ & 99.5 & 0.75 & \cellcolor{rightsign}$+0.68$ & \cellcolor{rightsign}$+0.75$ \\
Bursts, three frames and actions & 99.8 & 0.02 & \cellcolor{rightsign}$+1.05$ & \cellcolor{rightsign}$+1.06$ & 99.7 & 0.25 & \cellcolor{rightsign}$+1.00$ & \cellcolor{rightsign}$+1.00$ \\
\bottomrule
\end{tabular}
\end{table}

\paragraph{Other training data.} As shown in Table~\ref{tab:alleffects}, the sign remains wrong with a single frame for all levels of noise, as discussed in Sec.~\ref{sec:theory:excitation}. Matched variance refers to a deterministic expert that reacts more strongly to the closing speed, such that its actions vary as much as those with noise of 0.43\,m/s$^2$. Its effect remains reversed as well, although the interval is wide, and does not differ significantly from this level of noise over five steps with 3 seeds (Table~\ref{tab:results}). To study whether varied actions alone are sufficient, we also replace half of the expert data with random driving, where the acceleration consists only of the noise of the highest level, while the expert steers with the steering noise of the same level. As the car does not react to the traffic, 77\% of these episodes end in a crash, and about half of the transitions with random driving are from the time before such a crash. With a single frame, the effect remains reversed for all 5 seeds.

To study whether this changes when the motion is visible, we also train predictors with three frames on the frozen encoders of both types of data, which were added after the results with noise. With half random driving, three frames and the previous actions, the effect is still reversed after one step, but positive after five steps. Since the other half of these data is expert driving without noise, this is similar to noise that is only present in a part of the drives (Appendix~\ref{app:replay}). For matched variance, the first 3 seeds do not give a clear result after one step when the previous actions are also given ($-0.94$ [$-3.88$, 2.00]), such that we add 2 further seeds, as fixed beforehand. Over all 5 seeds, the effect remains reversed after one step, with and without the previous actions. This indicates that varying the actions more is not sufficient when they still depend on the traffic, even if the motion is visible.

For the independent bursts, the acceleration and the steering consist of the noise alone, such that they do not depend on the state, and the expert does not keep the lane during the burst. Although the variance of their executed acceleration is also about 10\% higher, their learned effect at one step is not significantly higher than for the bursts that add the noise to the action of the expert (Table~\ref{tab:results}).

\paragraph{Speeds.} When the ego speed and the closing speed are given to the predictor along with the action, the results for noise are similar to those with three frames and the previous actions. A part of the effect over multiple steps is supplied by these inputs, since the later speeds are computed from the actions while assuming that the car ahead keeps its speed. We keep 4 of these models for which the $R^2$ of the gap probe is slightly below 0.5 (0.46--0.49), since the mean effects for bursts and independent bursts have the same signs without them.

\paragraph{Other models and losses.} We train 38 further models to study whether the reversed effect depends on the model. The larger model uses a ViT-small encoder and a predictor of width 384 with 4{,}096 hidden units, and keeps the size of the latent. The action recovery loss trains an additional network to recover the action from two consecutive latents, and is added with a weight of 0.1, which was not tuned. The third model receives the action that the expert intended before the noise was added, along with the executed action. During a rollout, the intended action is held at its value at the start.

\begin{table}[!htb]
\centering
\caption{Further models in the simulator (AER, mean $\pm$ 95\% interval over seeds). Noise and bursts have a standard deviation of 2.14\,m/s$^2$. The colors are those of Table~\ref{tab:alleffects}. The main models with a single frame are given for the same three seeds in Table~\ref{tab:further}.}
\label{tab:baselines}
\footnotesize
\setlength{\tabcolsep}{4pt}
\medmuskip=1mu
\begin{tabular}{@{}lccc}
\toprule
Model and training data & Seeds & 1 step & 5 steps \\
\midrule
\multicolumn{4}{@{}l}{\emph{Single frame}} \\
Larger model, expert only & 3 & \cellcolor{wrongsign}$-15.29 \pm \leftpad9.33$ & \textcolor{probefail}{$-2.53 \pm 0.72$} \\
Action recovery loss, expert only & 3 & \cellcolor{wrongsign}$-16.44 \pm 10.06$ & \cellcolor{wrongsign}$-2.57 \pm 1.05$ \\
Larger model, noise & 3 & \cellcolor{wrongsign}$\leftpad-0.49 \pm \leftpad0.26$ & \cellcolor{wrongsign}$-0.07 \pm 0.02$ \\
Action recovery loss, noise & 3 & \cellcolor{wrongsign}$\leftpad-0.34 \pm \leftpad0.13$ & \cellcolor{wrongsign}$-0.05 \pm 0.02$ \\
Intended action, noise & 5 & \cellcolor{rightsign}$\leftpad+0.86 \pm \leftpad0.13$ & \cellcolor{rightsign}$+0.17 \pm 0.02$ \\
Larger model, bursts & 3 & $\leftpad+0.47 \pm \leftpad0.58$ & \cellcolor{rightsign}$+0.12 \pm 0.08$ \\
\addlinespace[4pt]
\multicolumn{4}{@{}l}{\emph{Larger model, new predictor on the frozen encoder}} \\
Expert only, three frames & 3 & \cellcolor{wrongsign}$\leftpad-9.23 \pm \leftpad3.24$ & \textcolor{probefail}{$-2.16 \pm 0.56$} \\
Expert only, three frames and actions & 3 & \cellcolor{wrongsign}$-11.54 \pm \leftpad3.38$ & \textcolor{probefail}{$-2.45 \pm 0.43$} \\
Noise, three frames & 3 & $\leftpad+0.20 \pm \leftpad0.25$ & \cellcolor{rightsign}$+0.15 \pm 0.00$ \\
Noise, three frames and actions & 3 & \cellcolor{rightsign}$\leftpad+0.39 \pm \leftpad0.27$ & \cellcolor{rightsign}$+0.53 \pm 0.05$ \\
Bursts, three frames & 3 & \cellcolor{rightsign}$\leftpad+0.76 \pm \leftpad0.23$ & \cellcolor{rightsign}$+0.25 \pm 0.05$ \\
Bursts, three frames and actions & 3 & \cellcolor{rightsign}$\leftpad+0.83 \pm \leftpad0.18$ & $-0.13 \pm 0.18$ \\
\bottomrule
\end{tabular}
\end{table}

As shown in Table~\ref{tab:baselines}, neither the larger model nor the action recovery loss corrects the sign, for expert data as well as for noise. For the larger model, we also train predictors with three frames on its frozen encoder. With expert-only data, the one-step effect remains reversed with three frames and with the previous actions, and the mean effects have the same signs as for the main models in Table~\ref{tab:effect} for all types of data. Hence, the size of the model is not the reason why visible motion alone does not correct its sign. The intended action corrects the sign for noise at one step for all 5 seeds, compared to $-0.20$ for the main models with these seeds. When it is given, only the noise remains in the executed action, which does not depend on the hidden motion. As for the other models with a single frame, little of the effect is recovered over five steps.

\subsection{Models with visible motion}
\label{app:motion}

\paragraph{Three frames.} We freeze the encoder and projector of the single-frame models of five seeds, and train a new predictor on the latents of the current frame and two past frames, 0.5\,s apart, along with the actions between them. The transitions, the optimizer and the number of steps are the same as for the main models, and so are the probe and its ceiling. New predictors with a single frame result in the same sign as the main models for all 15 combinations of data and seed. When the encoder is instead trained together with the predictor, which was part of the main experiments, the $R^2$ of the gap probe is only 0.33--0.46 for 5 of the 6 models, and we do not interpret them.

\paragraph{Past frames or previous actions.} To determine which of the two inputs corrects the effect, we train 20 further predictors after obtaining the results with three frames, using the same frozen encoders and transitions, for noise and bursts at the highest level. For past frames only, which are the models with three frames in Table~\ref{tab:effect}, the previous actions are set to zero. For previous actions only, the latent of the current frame is repeated three times, both during training and in the rollouts.

With noise, the past frames alone correct the sign at one step, whereas the previous actions alone do not, in agreement with the regression in Table~\ref{tab:datalimit}, although the AER is lower than that of the regression (0.37 compared to 0.69). We had also fixed that the visible motion alone would only be considered to carry the effect over five steps if the entire interval was above 0.2, which is not the case for noise (Table~\ref{tab:effect}). With bursts, the past frames alone result in the correct sign at one and five steps, whereas the previous actions alone result in the wrong sign at five steps (Table~\ref{tab:alleffects}).

\begin{figure}[!htb]
\centering
\includegraphics[width=\linewidth]{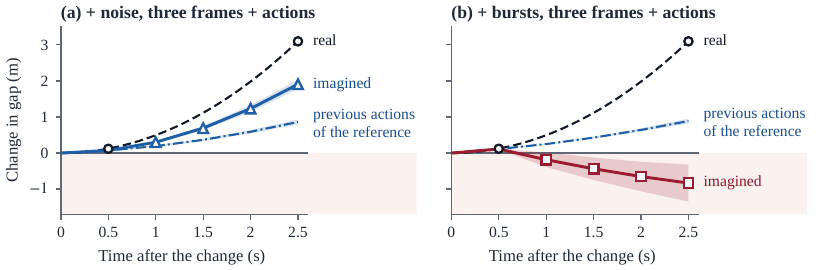}
\caption{Change in the gap when braking 1\,m/s$^2$ harder, for predictors with three frames and the previous actions, trained on (a) noise and (b) bursts at the highest level (mean and 95\% interval over 5 seeds). The dash-dotted lines show the same rollouts with the previous actions of the reference, in which the executed action is held. The real change is measured after 0.5 and 2.5\,s (circles), and the dashed line between them is quadratic in time. Red shows the wrong sign and blue the correct one. For expert-only data, the imagined change is $-7.7$\,m after 2.5\,s.}
\label{fig:pasttime}
\end{figure}

\paragraph{Bursts over multiple steps.} To study why bursts with three frames and the previous actions result in the wrong sign over five steps, we repeat the rollouts while replacing the previous actions of the imagined steps with those of the reference. This post-hoc analysis was planned after obtaining the results in Table~\ref{tab:effect} and before running it. The five-step AER changes from $-0.27$ to 0.29 [0.26, 0.31] for bursts, from 0.62 to 0.28 [0.26, 0.30] for noise, and from $-2.49$ to $-2.96$ [$-$3.47, $-$2.44] for expert-only data. Hence, the predictor trained with noise uses the changed previous actions to propagate a part of the effect, whereas for bursts they result in the wrong sign. As shown in Fig.~\ref{fig:pasttime}, this already occurs at the second step, where the two rollouts only differ in the previous action. For bursts, this input alone changes the imagined gap from 0.25\,m to $-0.19$\,m, with a negative value for all 5 seeds.

\paragraph{Three further seeds.} After obtaining the results with five seeds, we also train the predictors with three frames for the seeds 6 to 8 of the main models, both with and without the previous actions. This includes expert-only data, noise and bursts, as well as noise on the encoder of the expert-only data (Appendix~\ref{app:replay}). All 48 values have the same sign as the mean over the first five seeds. With noise and the previous actions, the effect ranges from 0.49 to 0.62 after one step and from 0.57 to 0.62 after five steps. The other results in this section are based on the first five seeds.

\subsection{Prediction error on held-out drives}
\label{app:validation}

To study whether a reversed effect is visible in the prediction error, we evaluate the predictors on 2{,}000 states per seed from held-out drives, using the actions that were executed in them. We use drives of the expert, and drives with noise of 2.14\,m/s$^2$. All predictors use the encoder trained on expert-only data, such that the errors of their latents can be compared. This analysis was added after obtaining the other results, and its comparisons were fixed before computing the errors.

Table~\ref{tab:validation} shows the mean squared error of the latent, relative to a latent that does not change. With three frames and the previous actions, the one-step error on expert drives is lower for expert-only data than for noise (difference 0.91 [0.53, 1.28]), although the effect is reversed for the former and nearly correct for the latter (Appendix~\ref{app:replay}). On drives with noise, it is the other way around (difference $-1.19$ [$-1.37$, $-1.00$]). Hence, a validation on expert driving selects the model that reverses the effect, whereas drives with varied actions reveal the error.

\begin{table}[!htb]
\centering
\caption{Prediction error on held-out drives with the executed actions (mean $\pm$ 95\% interval over 5 seeds). For the latent, the mean squared error is given as a multiple of the error of a latent that does not change. For the gap, the root mean square error is given. In the last row, the gap is read from the real later frames, for which the error of the latent is zero by definition.}
\label{tab:validation}
\footnotesize
\setlength{\tabcolsep}{4.5pt}
\medmuskip=1mu
\begin{tabular}{@{}lcccccc@{}}
\toprule
 & \multicolumn{3}{c}{Expert drives} & \multicolumn{3}{c}{Drives with noise} \\
\cmidrule(lr){2-4} \cmidrule(l){5-7}
 & \multicolumn{2}{c}{Latent} & Gap (m) & \multicolumn{2}{c}{Latent} & Gap (m) \\
Training data & 1 step & 5 steps & 5 steps & 1 step & 5 steps & 5 steps \\
\midrule
\multicolumn{7}{@{}l}{\emph{Three frames}} \\
Expert only & $0.28 \pm 0.02$ & $0.40 \pm 0.03$ & $2.43 \pm 0.10$ & $1.46 \pm 0.11$ & $1.34 \pm 0.09$ & $6.18 \pm 0.71$ \\
+ noise & $1.17 \pm 0.31$ & $0.64 \pm 0.05$ & $3.56 \pm 0.52$ & $0.49 \pm 0.02$ & $0.64 \pm 0.02$ & $4.22 \pm 0.45$ \\
\addlinespace[4pt]
\multicolumn{7}{@{}l}{\emph{Three frames + actions}} \\
Expert only & $0.28 \pm 0.02$ & $0.39 \pm 0.03$ & $2.42 \pm 0.11$ & $1.62 \pm 0.18$ & $1.35 \pm 0.12$ & $7.28 \pm 1.49$ \\
+ noise & $1.18 \pm 0.36$ & $0.62 \pm 0.02$ & $3.86 \pm 0.38$ & $0.44 \pm 0.03$ & $0.49 \pm 0.01$ & $4.14 \pm 0.34$ \\
\addlinespace
Nothing changes & 1 & 1 & $2.39 \pm 0.11$ & 1 & 1 & $3.54 \pm 0.06$ \\
Real later frames & 0 & 0 & $2.22 \pm 0.17$ & 0 & 0 & $3.55 \pm 0.46$ \\
\bottomrule
\end{tabular}
\end{table}

On expert drives, the predictor trained with noise is not more accurate after one step than assuming that the latent does not change. The gap read from the predicted latents is also not more accurate than a constant gap for any model. A large part of this error is already present when the gap is read from the real later frames. When the executed action is held instead, as in the other experiments, the error of the gap after five steps is also higher with noise than with expert-only data, by 1.12 to 1.37\,m.

\subsection{Other drivers}
\label{app:drivers}

Our expert follows a single rule, which could be the reason for the reversed effect. To study this, we replace its acceleration with that of three other drivers, while the steering, the lane changes, the traffic, the noise and the training of the models remain the same (5 seeds for each setting).

\begin{table}[!htb]
\centering
\caption{Learned effect after one step for three other drivers in the simulator (AER, mean $\pm$ 95\% interval over 5 seeds). The regression uses the states of their training drives, as in Table~\ref{tab:datalimit} (boosted trees, mean over 3 seeds). Noise is at the highest level (2.14\,m/s$^2$). The colors are those of Table~\ref{tab:alleffects}.}
\label{tab:drivers}
\small
\medmuskip=1mu
\begin{tabular}{@{}lcccc}
\toprule
 & \multicolumn{2}{c}{Single frame} & \multicolumn{2}{c}{Three frames and actions} \\
\cmidrule(lr){2-3} \cmidrule(l){4-5}
Driver & Without noise & Noise & Without noise & Noise \\
\midrule
\multicolumn{5}{@{}l}{\emph{Regression on the states}} \\
Planner & $-15.2$ & $-0.44$ & $-8.60$ & $+0.94$ \\
Reinforcement learning & $-18.9$ & $-0.36$ & $-14.0$ & $+0.95$ \\
Human-like & $-10.2$ & $-0.26$ & $-4.49$ & $+0.94$ \\
\addlinespace[4pt]
\multicolumn{5}{@{}l}{\emph{Latent model}} \\
Planner & \cellcolor{wrongsign}$-17.7 \pm 2.3$ & \cellcolor{wrongsign}$-0.41 \pm 0.16$ & \cellcolor{wrongsign}$-11.1\rightpad \pm 1.4\rightpad$ & \cellcolor{rightsign}$+0.69 \pm 0.24$ \\
Reinforcement learning & \cellcolor{wrongsign}$-21.1 \pm 3.7$ & \cellcolor{wrongsign}$-0.33 \pm 0.10$ & \cellcolor{wrongsign}$-13.3\rightpad \pm 2.5\rightpad$ & \cellcolor{rightsign}$+0.72 \pm 0.16$ \\
Human-like & \cellcolor{wrongsign}$-13.7 \pm 3.9$ & \cellcolor{wrongsign}$-0.13 \pm 0.09$ & \cellcolor{wrongsign}$\leftpad-7.92 \pm 0.51$ & \cellcolor{rightsign}$+0.58 \pm 0.11$ \\
\addlinespace[4pt]
\multicolumn{5}{@{}l}{\emph{Image model}} \\
Planner & \cellcolor{wrongsign}$-14.7 \pm 0.4$ & \cellcolor{wrongsign}$-0.27 \pm 0.04$ & \cellcolor{rightsign}$\leftpad+0.85 \pm 0.03$ & \cellcolor{rightsign}$+1.04 \pm 0.01$ \\
Reinforcement learning & \cellcolor{wrongsign}$-20.7 \pm 1.6$ & \cellcolor{wrongsign}$-0.13 \pm 0.03$ & \cellcolor{rightsign}$\leftpad+0.92 \pm 0.06$ & \cellcolor{rightsign}$+1.03 \pm 0.01$ \\
Human-like & \cellcolor{wrongsign}$-14.2 \pm 0.5$ & \cellcolor{wrongsign}$-0.12 \pm 0.03$ & \cellcolor{rightsign}$\leftpad+0.84 \pm 0.04$ & \cellcolor{rightsign}$+1.00 \pm 0.01$ \\
\bottomrule
\end{tabular}
\end{table}

\paragraph{Drivers.} Every 0.1\,s, each driver receives the gap, the ego speed and the speed of the car ahead. The planner predicts the next 4\,s for 33 constant accelerations, assuming that the car ahead keeps its speed, and selects the one with the lowest cost, which increases for short gaps, deviations from 25\,m/s and strong accelerations. The learned driver is a small network, which is trained with reinforcement learning (PPO~\cite{schulman2017ppo}) in a simple car-following simulation, partly with our noise. It drives with its mean action, since the random part used in training would act as additional noise. The human-like driver follows the rule of our expert, but with a reaction time of 0.6\,s and with errors in the estimated gap and closing speed that change slowly, as modeled by Treiber et al.~\cite{treiber2006delays}. The drivers were chosen based on crashes and clipped actions alone, before calculating any effect.

\paragraph{Results.} As shown in Table~\ref{tab:drivers}, the signs are the same as those of our expert (Table~\ref{tab:effect}) in every setting. With a single frame and without noise, the effect is reversed for all three drivers, in the regression as well as in both types of model. This agrees with Sec.~\ref{sec:theory:highway}, since each of them brakes harder when it approaches the car ahead faster, while a single frame does not show the closing speed. Noise with three frames and the previous actions corrects the sign for each driver, where the latent models learn 0.58 to 0.72 times the true effect, and the image models 1.00 to 1.04 times. These two comparisons were fixed for each driver before training the models, but after obtaining all other results, and are significant (one-sided $t$-tests with Holm's correction for the six comparisons of each type of model, $p < 0.001$). After five steps, all signs are the same as after one step, with an effect of $-3.51$ to $-2.20$ for a single frame without noise, and of 0.70 to 1.01 for the combination. The test states are from held-out drives of the same driver, and the signs of both comparisons also remain the same on the test states of our expert.

\section{Planning}
\label{app:planning}

To study whether the learned effect influences decisions, we use the models to control the acceleration of the ego car. We select 200 states from held-out episodes in which the car ahead has a distance of 35 to 60\,m and the ego car closes in at 1.5 to 8\,m/s. The goal is to keep a gap of 35\,m for 10\,s. At each step, a planner compares constant accelerations from $-2$ to 2\,m/s$^2$, and selects the one for which the predicted gap after 2.5\,s is closest to the goal. All settings were fixed using the true simulator, the expert and a car without control, before any model was used. The comparison of the first action was added after obtaining the other results.

\begin{table}[!htb]
\centering
\caption{Planning in the simulator from 200 states, with the mean and 95\% interval over 5 seeds. The gap error is the mean absolute difference from 35\,m over the last 5\,s. The first action is wrong when it has the opposite direction of the action selected using the true simulator. The expert keeps a larger gap than the goal. Since the car without control does not select an action, no value is given.}
\label{tab:planning}
\small
\begin{tabular}{@{}lccc@{}}
\toprule
Planner & Crashed & Gap error (m) & First action wrong \\
\midrule
Expert only, single frame & 2.0\% & 51.4 [49.0, 53.7] & 92\% \\
Expert only, three frames + actions & 2.5\% & 54.4 [49.6, 59.3] & 94\% \\
Noise, single frame & 4.0\% & 45.6 [35.9, 55.2] & 86\% \\
Noise, three frames + actions & 47.0\% & 19.3 [16.5, 22.1] & 7\% \\
Bursts, single frame & 64.5\% & 28.5 [24.4, 32.7] & 29\% \\
Bursts, three frames + actions & 5.5\% & 43.6 [33.6, 53.5] & 83\% \\
\midrule
True simulator & 0.0\% & 0.8 [0.7, 0.8] & 0\% \\
Expert & 0.0\% & 9.5 [8.7, 10.3] & 75\% \\
No control & 6.0\% & 11.0 [10.0, 12.1] & -- \\
\bottomrule
\end{tabular}
\end{table}

As shown in Table~\ref{tab:planning}, the models with a reversed effect select a first action in the opposite direction of the one selected with the true simulator for most of the starts. They only crash in 2 to 6\% of the starts, since they fall far behind the car ahead. The models with a clearly positive effect approach the car ahead, but often crash. We attribute this to the encoders, which do not provide short gaps accurately, since expert driving hardly contains them. With the encoder trained on expert-only data (Appendix~\ref{app:replay}), the model with noise, three frames and the previous actions, whose AER is 1.08, crashes in 42.5\% of the starts (post-hoc), which is not significantly lower (difference $-4.5$ points [$-12.2$, 3.2]), and results in a gap error of 17.5\,m. No model results in a smaller error than a car that keeps its speed.

\section{Recorded driving}
\label{app:logs}

The analyses in this section were added after obtaining the main results in the simulator. The regressions on highD and NGSIM were added first, followed by the world models on highD, the other datasets, and the noise in replay. The limits for the probe and the comparisons were fixed before training the corresponding models, while analyses that were added after observing these results are marked as post-hoc.

\subsection{Regression}
\label{app:regression}

\paragraph{Data.} Table~\ref{tab:regressions} lists the nine datasets. The gap is measured by a radar for comma2k19, from drone or roadside video for highD and NGSIM, and from tracked 3D boxes for the others, which are estimated from a single camera for ROADWork4D. The speed is measured by the car for comma2k19, and is otherwise obtained from the recorded path of the car using a quadratic fit over 0.6 to 1\,s.

The drivers are documented to be human for highD, NGSIM and nuPlan, while the documentation of the other datasets does not exclude the use of driver assistance. As the positions of nuPlan, of which we use the recordings from Pittsburgh, are obtained by an offline method that uses the whole recording, we only interpret the sign for this dataset. The labels of ROADWork4D contain vehicles only up to about 20\,m ahead, such that a car that drives away leaves the data. This does not influence the result, since the effect is similar for gaps below 15\,m, for which this hardly occurs within one step ($-3.02$ [$-3.56$, $-2.48$] with a single frame and 0.77 [0.60, 0.94] with three frames).

\paragraph{Method.} For each moment with a car ahead that remains the same, we regress the change in the gap over the next 0.5\,s on the mean acceleration of the car over the same time. The regression is quadratic in the remaining inputs, which are the gap for a single frame, and additionally the changes in the gap over the two previous intervals of 0.5\,s for three frames. We use moments with a speed of at least 3\,m/s (12\,m/s for comma2k19 and TruckDrive) and gaps of up to 60\,m for cars, 90\,m for highD and comma2k19, and 120\,m for trucks. Moments with an absolute acceleration above 5\,m/s$^2$ (4\,m/s$^2$ for ROADWork4D) are left out, as are those without the speeds of the two previous steps, so that the regressions with all inputs use the same moments. The true effect is $-0.125$\,m for each m/s$^2$. The intervals are obtained by resampling whole drives, and are only approximate for NGSIM, which has six periods, for which the effect is between $-1.6$ and $-0.8$ with a single frame and between 0.8 and 1.0 with three frames.

\begin{table}[!htb]
\centering
\caption{Effect of the acceleration of a car on its gap after 0.5\,s, estimated from recorded driving using a quadratic regression, as a multiple of the true effect with 95\% intervals. The speed and the gap are medians.}
\label{tab:regressions}
\footnotesize
\setlength{\tabcolsep}{6pt}
\begin{tabular}{@{}lcccc@{}}
\toprule
 & Moments / & Speed (m/s) / & & \\
Dataset & drives & gap (m) & Single frame & Three frames \\
\midrule
comma2k19 & 92{,}214 / 175 & 28 / 56 & $-7.43$ [$-7.96$, $-6.92$] & $1.21$ [$1.09$, $1.31$] \\
highD & 1{,}723{,}579 / 60 & 27 / 35 & $-4.72$ [$-4.95$, $-4.52$] & $0.75$ [$0.71$, $0.81$] \\
NGSIM & 1{,}237{,}745 / 6 & 8 / 13 & $-1.14$ [$-1.38$, $-0.92$] & $0.94$ [$0.87$, $1.00$] \\
TruckDrive & 6{,}429 / 22 & 28 / 79 & $-4.75$ [$-7.49$, $-2.25$] & $0.81$ [$0.50$, $1.12$] \\
MAN TruckScenes & 8{,}398 / 64 & 23 / 60 & $-3.61$ [$-7.22$, $-2.04$] & $0.20$ [$0.09$, $0.44$] \\
ROADWork4D & 4{,}333 / 158 & 5 / 14 & $-3.11$ [$-3.58$, $-2.64$] & $0.79$ [$0.64$, $0.94$] \\
Argoverse 2 & 4{,}499 / 504 & 7 / 20 & $-4.42$ [$-5.05$, $-3.83$] & $0.85$ [$0.71$, $1.00$] \\
nuScenes & 2{,}745 / 58 & 7 / 23 & $-5.53$ [$-7.74$, $-4.09$] & $1.16$ [$0.79$, $1.62$] \\
nuPlan & 98{,}562 / 48 & 7 / 24 & $-8.99$ [$-9.40$, $-8.57$] & $0.28$ [$0.24$, $0.33$] \\
\bottomrule
\end{tabular}
\end{table}

\paragraph{Choice of the limits.} The signs in Table~\ref{tab:regressions} do not depend on the limits for the speed and the gap. When the same limits of 3\,m/s and 60\,m are used for all datasets, the effect is $-1.14$ to $-6.45$ with a single frame and 0.33 to 1.16 with three frames, excluding nuPlan. We only compare the signs of different datasets, since the magnitudes depend on the traffic, on the accuracy of the recorded acceleration and on the way it is obtained. With boosted trees instead of the quadratic regression, the signs also remain the same, except that the interval for TruckDrive with three frames includes zero (0.41 [$-$0.24, 0.82]). When the ego speed is given along with a single frame, the effect remains reversed for all nine datasets.

In a first version of the regression on highD and NGSIM, with past frames that are at most 0.2\,s old, the signs are the same. There, adding the ego speed and the closing speed to a single frame also corrects the sign (0.55 and 0.80), whereas the ego speed alone does not. This suggests that the hidden motion that the drivers react to is mainly the motion relative to the car ahead.

\paragraph{MAN TruckScenes.} The effect for MAN TruckScenes with three frames is much smaller than for the others, which we attribute to the acceleration of these trucks, since it cannot be obtained accurately from their recorded positions. With the speed measured in the truck, the effect is 1.02 [0.68, 1.50], as compared to 0.20 for the same moments (post-hoc). With the acceleration sensor of the truck, which also measures the slope of the road and vibrations, it is only 0.31 [0.10, 0.52]. When each of the three measurements is used as an instrumental variable for another one, which removes the errors that they do not share, the effect is 0.85 to 1.29 (95\% intervals between 0.25 and 2.47). This assumes that the errors of two measurements are independent of each other and of those of the gap. Since the inertial sensors of the truck provide both the speed and the acceleration~\cite{fent2024truckscenes}, their errors may be related. However, the four pairs with the recorded positions result in the same range.

\paragraph{Errors in the recorded positions.} An error in the position of the car changes the gap and the acceleration at the same time. In a simulation in which all cars drive at constant speeds and the position error varies over 0.6 to 3\,s, the regression with three frames results in 1.35 to 1.68, and with a single frame in $-0.41$ to $-0.51$. Hence, a positive value with three frames does not prove that the actions vary, whereas the values of $-1.1$ to $-9.0$ with a single frame cannot be explained by such errors. For ROADWork4D, we also compute the past changes in the gap from the size of the 2D boxes in the image. This results in 0.37 [0.09, 0.70] instead of 0.79 with three frames, which we partly attribute to the noise of the 2D boxes.

\paragraph{Previous actions.} The regression with the two previous actions is only meaningful when the speed does not depend on later positions. For comma2k19, where this is the case, the effect is reversed ($-1.37$ [$-1.58$, $-1.19$]), since the three frames and the previous actions explain 89\% of the variance of the next action, compared to 31\% without the actions. When the gap, the ego speed and the closing speed are given instead, the effect is positive (0.61 [0.57, 0.66]). For highD, the result depends on how the acceleration is obtained. The world models receive the acceleration that is provided with highD, which is smooth. On the test recordings of Appendix~\ref{app:recordedmodels}, the three frames and the two previous actions then explain 99\% of the variance of the next action, and the effect is reversed ($-6.7$). When the acceleration is instead computed from the positions, as in Table~\ref{tab:regressions}, they only explain 45\%, and the effect is positive (0.80). With three frames alone, it is positive for both (1.07 and 0.92). For NGSIM, the three frames and the previous actions only explain 17\% in the training recordings, and the effect remains positive (0.90).

\subsection{World models}
\label{app:recordedmodels}

Table~\ref{tab:recordedfull} shows the results after five steps for the models of Table~\ref{tab:recorded}, along with those after one step that Table~\ref{tab:recorded} does not contain. The predictors are trained on the latents of frozen encoders as in Appendix~\ref{app:motion}, while the encoders differ between the datasets, as described below.

\begin{table}[!htb]
\centering
\caption{Learned effect after five steps for the world models trained on recorded driving, and after one step for those that are not part of Tables~\ref{tab:recorded} and~\ref{tab:endtoend} (AER, mean $\pm$ 95\% interval over 5 models). The colors are those of Table~\ref{tab:recorded}. Values in gray are not interpreted, since the mean probe ceiling is below 0.7. Close cars are the third of the test states with the smallest gaps.}
\label{tab:recordedfull}
\footnotesize
\medmuskip=1mu
\setlength{\tabcolsep}{7pt}
\begin{tabular}{@{}lccc}
\toprule
Training data & Single frame & Three frames & Three frames + actions \\
\midrule
\multicolumn{4}{@{}l}{\emph{Recorded driving, five steps}} \\
highD & \cellcolor{wrongsign}$-1.41 \pm 0.18$ & \cellcolor{wrongsign}$-0.25 \pm 0.07$ & \cellcolor{wrongsign}$-0.74 \pm 0.16$ \\
NGSIM & \textcolor{probefail}{$-0.18 \pm 0.03$} & \textcolor{probefail}{$-0.05 \pm 0.05$} & \textcolor{probefail}{$+0.12 \pm 0.05$} \\
comma2k19 & \textcolor{probefail}{$-1.76 \pm 0.50$} & \textcolor{probefail}{$-1.89 \pm 0.34$} & \textcolor{probefail}{$-1.94 \pm 0.40$} \\
ROADWork4D & \textcolor{probefail}{$-0.56 \pm 0.07$} & \textcolor{probefail}{$-0.50 \pm 0.09$} & \textcolor{probefail}{$-0.49 \pm 0.08$} \\
TruckDrive & \cellcolor{wrongsign}$-1.05 \pm 0.78$ & \cellcolor{wrongsign}$-0.88 \pm 0.36$ & \cellcolor{wrongsign}$-0.97 \pm 0.50$ \\
highD, image model & \cellcolor{wrongsign}$-1.08 \pm 0.07$ & \cellcolor{rightsign}$+0.77 \pm 0.05$ & $+0.00 \pm 0.06$ \\
NGSIM, image model & \cellcolor{wrongsign}$-0.17 \pm 0.03$ & \cellcolor{rightsign}$+0.53 \pm 0.03$ & \cellcolor{rightsign}$+1.00 \pm 0.03$ \\
comma2k19, end to end & \textcolor{probefail}{$-2.00 \pm 0.38$} & \textcolor{probefail}{$-1.57 \pm 0.28$} & \textcolor{probefail}{$-1.58 \pm 0.28$} \\
ROADWork4D, end to end, gap labels & \textcolor{probefail}{$-0.49 \pm 0.08$} & \textcolor{probefail}{$-0.41 \pm 0.04$} & \textcolor{probefail}{$-0.40 \pm 0.04$} \\
TruckDrive, end to end, gap labels & \textcolor{probefail}{$-0.27 \pm 0.10$} & \textcolor{probefail}{$-0.26 \pm 0.60$} & \textcolor{probefail}{$-0.26 \pm 0.53$} \\
comma2k19, close cars & \cellcolor{wrongsign}$-1.74 \pm 0.94$ & \cellcolor{wrongsign}$-1.46 \pm 0.59$ & \cellcolor{wrongsign}$-1.53 \pm 0.58$ \\
comma2k19, close cars, end to end & \cellcolor{wrongsign}$-1.56 \pm 0.35$ & \cellcolor{wrongsign}$-1.29 \pm 0.18$ & \cellcolor{wrongsign}$-1.34 \pm 0.16$ \\
\addlinespace[4pt]
\multicolumn{4}{@{}l}{\emph{Replay of recorded driving with added noise (in m/s\smash{$^2$}), five steps}} \\
highD, noise 0.43 & \cellcolor{wrongsign}$-0.47 \pm 0.12$ & \cellcolor{rightsign}$+0.16 \pm 0.05$ & \cellcolor{rightsign}$+0.24 \pm 0.03$ \\
highD, noise 2.14 & \cellcolor{rightsign}$+0.08 \pm 0.06$ & \cellcolor{rightsign}$+0.38 \pm 0.05$ & \cellcolor{rightsign}$+0.78 \pm 0.09$ \\
highD, noise 2.14, image model & \cellcolor{rightsign}$+0.08 \pm 0.01$ & \cellcolor{rightsign}$+0.79 \pm 0.01$ & \cellcolor{rightsign}$+0.96 \pm 0.01$ \\
highD in CARLA, no noise & \cellcolor{wrongsign}$-1.20 \pm 0.42$ & \cellcolor{wrongsign}$-0.50 \pm 0.48$ & \cellcolor{wrongsign}$-1.09 \pm 0.34$ \\
highD in CARLA, noise 0.43 & \cellcolor{wrongsign}$-0.49 \pm 0.15$ & $-0.11 \pm 0.16$ & $+0.05 \pm 0.25$ \\
highD in CARLA, noise 2.14 & \cellcolor{rightsign}$+0.14 \pm 0.10$ & \cellcolor{rightsign}$+0.45 \pm 0.11$ & \cellcolor{rightsign}$+0.90 \pm 0.15$ \\
NGSIM, noise 0.43 & \textcolor{probefail}{$-0.15 \pm 0.04$} & \textcolor{probefail}{$-0.01 \pm 0.03$} & \textcolor{probefail}{$+0.20 \pm 0.06$} \\
NGSIM, noise 2.14 & \textcolor{probefail}{$-0.00 \pm 0.02$} & \textcolor{probefail}{$+0.17 \pm 0.05$} & \textcolor{probefail}{$+0.51 \pm 0.15$} \\
NGSIM, noise 2.14, image model & \cellcolor{rightsign}$+0.02 \pm 0.01$ & \cellcolor{rightsign}$+0.66 \pm 0.02$ & \cellcolor{rightsign}$+0.97 \pm 0.01$ \\
\addlinespace[4pt]
\multicolumn{4}{@{}l}{\emph{Replay of recorded driving with added noise (in m/s\smash{$^2$}), one step}} \\
highD, noise 0.43 & \cellcolor{wrongsign}$-2.06 \pm 0.87$ & \cellcolor{rightsign}$+0.60 \pm 0.26$ & \cellcolor{rightsign}$+0.37 \pm 0.34$ \\
highD in CARLA, no noise & \cellcolor{wrongsign}$-5.61 \pm 1.67$ & $-1.84 \pm 2.01$ & \cellcolor{wrongsign}$-7.38 \pm 1.78$ \\
highD in CARLA, noise 0.43 & \cellcolor{wrongsign}$-2.26 \pm 0.83$ & $-0.41 \pm 0.57$ & $-0.43 \pm 0.44$ \\
NGSIM, noise 0.43 & \cellcolor{wrongsign}$-0.77 \pm 0.15$ & \cellcolor{wrongsign}$-0.12 \pm 0.12$ & $-0.03 \pm 0.11$ \\
\bottomrule
\end{tabular}
\end{table}

\paragraph{highD.} The frames are rendered from the recorded trajectories using our renderer. In a first attempt, all lanes were drawn and the car could be in any of them, and the probe ceilings of these models were only 0.34 to 0.39 (Table~\ref{tab:alleffects}). Since the encoder had lost the gap, we changed the view based on the reading of the gap alone, before reading any further effect. We now only draw the lane of the car, always at the same position. We use 40 recordings for training, 8 for validation, 8 for the probe and 4 for the test states. The action is the mean recorded acceleration over 0.5\,s, and the alternatives add $\pm 0.5$ and $\pm 1$\,m/s$^2$ to it while the car ahead keeps its recorded motion. The probe explains 92 to 94\% of the variance of the gap, with ceilings of 0.91 and 0.92 at one and five steps. The effect with a single frame is below zero (Holm $p = 8\times10^{-5}$), and three frames increase it (Holm $p = 2.3\times10^{-4}$).

When we use the frozen encoders from the simulator instead, the one-step effects of the 5 seeds spread from $-22$ to 31, although the ceilings are 0.92 and 0.98, and do not allow a conclusion. In a post-hoc analysis, we therefore read the gap from the principal components that contain 99\% of the variance of the latents, since directions with little variance can amplify the errors of the predictor. The mean one-step effect is then negative for all three inputs, both with the encoders trained on highD and with those from the simulator, where the intervals with three frames include zero, as in Table~\ref{tab:recorded}. In the simulator, this probe does not change the sign of any result.

\paragraph{Gaps read from the latents.} To study why three frames do not correct the sign for the world models, we repeat the regression on 31{,}329 moments of the test recordings of highD, using either the exact gaps or the gaps that the probe reads from the latents of the frames. As only four recordings and the episodes used for the world models are included, the values differ from Table~\ref{tab:regressions}. With three frames, the regression results in 1.07 on the exact gaps and in $-3.67$ [$-4.09$, $-3.25$] on the gaps read from the latents. With three frames and the previous actions, it results in $-6.3$ and $-32.5$. The change in the gap over 0.5\,s is read with an error of about 1.1\,m, such that a part of the closing speed remains hidden, although the frames contain it. To exclude that this only results from the probe, we also predict the action and the change in the gap from the latents themselves, using a small network and the training data of the 5 encoders. The effect is then $0.12 \pm 0.23$ and not different from zero, compared to $0.87 \pm 0.03$ for the exact gaps. These post-hoc analyses do not exclude other reasons.

\paragraph{NGSIM.} The frames are rendered in the same way as for highD, and the latents are obtained using the frozen encoders from the simulator. The gap is read from the principal components that contain 99\% of the variance. The probe explains 82 to 89\% of the variance of the gap, and the mean ceilings are 0.63 at one step and 0.70 at five steps. As the latter is slightly below our limit, we do not interpret the effect at five steps.

\begin{figure}[!htb]
\centering
\includegraphics[width=\linewidth]{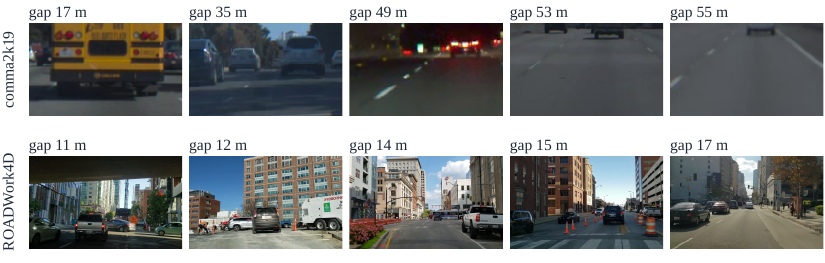}
\caption{Input images of the world models on comma2k19~\cite{schafer2018comma} and ROADWork4D~\cite{ghosh2026dash2sim}, with the gap to the car ahead. The images are chosen at random among the moments with a gap of 10 to 60\,m, one for each drive.}
\label{fig:examples}
\end{figure}

\paragraph{Camera images.} For comma2k19, ROADWork4D and TruckDrive, we use the center of the recorded images, which shows the road ahead (see Fig.~\ref{fig:examples} for examples). A frozen DINOv2 model (small) provides patch features, which are reduced to a latent of size 192 by a network with two attention layers. This network is trained to read the logarithm of the gap from single images. It does not receive any actions, and is only applied to drives on which it was not trained. Since the images of ROADWork4D and a part of those of TruckDrive are recorded every 0.2\,s, a step covers 0.6\,s for these two datasets instead of 0.5\,s.

The drives are divided into five groups, each of which is used for testing by one of the five models. The gap is then read using a ridge regression on the principal components of the latents that contain 99\% of their variance. As no frames after alternative actions exist, the true effect of a change of $\delta$ in the acceleration is $-\tfrac{1}{2}\delta t^2$, and for the ceiling, we compare the change in the gap that is read from the recorded later frames with the measured one (slope of a linear fit, where 1 is accurate). In first attempts, the view was wider, the images were smaller or the features were reduced using principal components, and the ceilings were below our limits, such that we changed these settings based on the reading of the gap alone. For comma2k19, ROADWork4D and TruckDrive, the probe explains 88\%, 58\% and 64\% of the variance of the gap. The mean ceilings are 0.67, 0.68 and 0.83 at one step and 0.62, 0.66 and 0.72 at five steps. Hence, we interpret the effect at five steps only for TruckDrive.

\paragraph{Comparisons.} For the four datasets other than highD, we fixed two comparisons each before training, with a Holm correction over all eight. The one-step effect with a single frame is below zero for all four (Holm $p \le 0.026$). Three frames increase the effect for NGSIM ($p = 1.0\times10^{-4}$) and ROADWork4D ($p = 0.026$), but not for TruckDrive ($p = 0.35$) and comma2k19 ($p = 1.0$).

\subsection{World models trained end to end}
\label{app:endtoend}

The encoders above are trained to read the gap. To study whether the effect is also reversed without this, we train the encoder and the predictor together on the frames and actions of comma2k19, as in the simulator and without gap labels. In a first attempt, five encoders trained from scratch read 0.33 of the change in the gap after one step, below our limit of 0.5. We then compared 35 settings, each on the same two of the five groups of drives. The settings were chosen based on the reading of the gap alone, before calculating any effect, and our limits remained the same. None of the 28 settings that are trained from scratch reaches the limit, with at most 0.44. An encoder that is trained only to read the gap reaches 0.59 at one step and 0.54 at five steps, which suggests that the images themselves limit how accurately the change is read. The chosen setting starts from DINOv2 and uses a latent that consists of a grid of $6 \times 10$ image regions, an encoder learning rate of $3\times10^{-6}$ and a SIGReg weight of 0.2.

\begin{table}[!htb]
\centering
\caption{World models trained end to end on recorded images, with the best setting of each dataset without and with gap labels (mean over five groups of drives, or two for TruckDrive without labels). The learned effect (AER, mean $\pm$ 95\% interval over 5 models) is given for the predictor trained together with the encoder, and for those trained afterwards on its frozen latents. The colors are those of Table~\ref{tab:recorded}, and values in gray are below our limits.}
\label{tab:endtoend}
\footnotesize
\medmuskip=1mu
\setlength{\tabcolsep}{2.2pt}
\begin{tabular}{@{}llccccccc}
\toprule
 & Gap & Gap & \multicolumn{2}{c}{Ceiling} & \multicolumn{4}{c}{Learned effect after one step} \\
\cmidrule(lr){4-5} \cmidrule(l){6-9}
Dataset & labels & explained & 1 step & 5 steps & Together & Single frame & Three frames & + actions \\
\midrule
comma2k19 & no & 80\% & 0.59 & \textcolor{probefail}{0.55} & \cellcolor{wrongsign}$-10.83 \pm 2.49$ & \cellcolor{wrongsign}$-10.67 \pm 1.36$ & \cellcolor{wrongsign}$-6.78 \pm 1.68$ & \cellcolor{wrongsign}$-9.23 \pm 1.48$ \\
ROADWork4D & no & \textcolor{probefail}{49\%} & 0.56 & \textcolor{probefail}{0.51} & \multicolumn{4}{c}{not calculated, since the reading is below our limits} \\
 & yes & 63\% & 0.73 & \textcolor{probefail}{0.69} & \cellcolor{wrongsign}$\leftpad-2.84 \pm 0.50$ & \cellcolor{wrongsign}$\leftpad-2.88 \pm 0.69$ & \cellcolor{wrongsign}$-2.17 \pm 0.36$ & \cellcolor{wrongsign}$-2.19 \pm 0.31$ \\
TruckDrive & no & \textcolor{probefail}{42\%} & \textcolor{probefail}{0.45} & \textcolor{probefail}{0.40} & \multicolumn{4}{c}{not calculated, since the reading is below our limits} \\
 & yes & 63\% & 0.74 & \textcolor{probefail}{0.67} & \cellcolor{wrongsign}$\leftpad-1.48 \pm 0.53$ & $\leftpad-1.23 \pm 3.24$ & $-0.76 \pm 2.04$ & $-1.08 \pm 2.01$ \\
\bottomrule
\end{tabular}
\end{table}

\paragraph{comma2k19.} The chosen setting was then trained on all five groups. As shown in Table~\ref{tab:endtoend}, its ceiling passes our limit after one step, but not after five steps, which also holds for the three groups that were not used to choose the setting (0.58 and 0.55). The effect after one step is reversed, also for a single-frame predictor that is trained afterwards on the frozen latents. Three frames increase the effect ($p = 1.9\times10^{-4}$, Holm correction over three comparisons), but do not correct the sign.

Since the reading mainly fails for distant cars, we also evaluate the third of the test states with the smallest gaps (up to 47\,m), which was added after the limit had failed for all distances. For these close cars, the mean ceilings are 0.88 and 0.78, or 0.99 and 0.83 for the encoders that are trained on the measured gaps, and the effect is also reversed after five steps for both types of encoder (Table~\ref{tab:recordedfull}). For NGSIM, the ceiling for close cars is only 0.25 after one step, such that we do not evaluate them separately.

The probe is fitted on images that fulfill the conditions of the test moments, \ie, steady driving on a highway with a car ahead. We introduced this after 8 of the first 42 runs, since a probe fitted on all labeled images, a third of which show slower traffic, explained none of the variance of the gap for the first encoders. With this previous probe, the chosen encoders only explain 41\% of the variance, which is below our limit of 50\%, and the effect is $-11.25$.

\paragraph{ROADWork4D and TruckDrive.} Without gap labels, the reading remains below our limits on these two datasets, such that we do not calculate the effect. With the setting of comma2k19, the ceilings of five encoders each are only 0.09 and 0.19 at one step. The gap is visible in the images, since the encoders of Table~\ref{tab:recorded}, which are trained on the measured gaps, pass the limit for both datasets. Since the gap is not part of the training objective, an encoder that is trained without gap labels has little incentive to represent it when a car ahead is rarely close. This may apply to TruckDrive, where a vehicle is within 60\,m on the path of the truck in 7\% of the labeled training clips, compared to 30\% for comma2k19. However, it does not explain the result on ROADWork4D, where this is the case for 42\% of the training clips.

We therefore compared 15 settings for ROADWork4D and seven for TruckDrive, and again chose them based on the reading of the gap alone. For both datasets, the best setting selects clips with a car ahead and removes the surroundings by only showing the center of the images, but the reading of the gap still remains below our limits (Table~\ref{tab:endtoend}). We therefore also train the encoder to read the measured gaps. For ROADWork4D, the effect after one step is then reversed for all predictors, close to the values in Table~\ref{tab:recorded}. For TruckDrive, it is reversed for the predictor that is trained together with the encoder, whereas the intervals of those that are trained afterwards include zero. Since the gap is a part of the training objective in these two settings, the results do not show that the effect is also reversed without gap labels on ROADWork4D and TruckDrive.

\subsection{Noise in replay}
\label{app:replay}

\paragraph{Method.} Every 0.5\,s, independent Gaussian noise is added to the recorded mean acceleration, which is limited to 5\,m/s$^2$, and the position of the car is computed again. The driver reacts to the difference from the recording that is caused by the noise. For this, we fit the recorded acceleration linearly to the gap, the closing speed and the ego speed on 6{,}000 vehicles of the training recordings. An episode ends before the car touches another vehicle, stands still or leaves the recorded section. More vehicles are added until there are 100k transitions. Without noise, this procedure results in the original frames. The predictors are trained as before, and the encoders, the probe and the test states are those without noise. The noise levels are the second and the highest level of the simulator. The third level was only added later, for highD with three frames and the previous actions. The comparison that we fixed beforehand is the one-step effect on highD with three frames, the previous actions and the highest level.

\paragraph{Results.} Bursts on highD, where one action is varied for a single step from each recorded state, also correct the sign with a single frame ($0.75 \pm 0.19$ after one step and $0.15 \pm 0.02$ after five steps). The same holds for bursts on NGSIM, with $0.35 \pm 0.14$ for the latent model and $0.61 \pm 0.08$ for the image model after one step (post-hoc). When the motion is visible, the noise also corrects the sign for the latent model on NGSIM and for highD in CARLA, but only at the highest level (Table~\ref{tab:recorded}), whereas 0.43\,m/s$^2$ is sufficient on highD (Table~\ref{tab:recordedfull}). The sign of the regression depends less on the noise, as shown in Fig.~\ref{fig:regression}(b, c). For highD with three frames and the previous actions, it is negative without noise ($-7.95$) and positive at every level of noise (0.53 to 0.99), while for NGSIM, it is already positive with three frames and no noise (0.87). The traffic in NGSIM is slow and dense, and with the highest level about 65\% of the episodes end before a contact with another vehicle, compared to 12\% for highD.

\paragraph{Camera images from CARLA.} We place the recorded vehicles of 5{,}194 cars from highD on a straight highway of CARLA 0.9.16~\cite{dosovitskiy2017carla}, and render the view of a camera in the car with a field of view of 20$^\circ$. The same cars are used without noise and with both levels. We also render 20{,}000 images after changed actions, with which the ceilings are 0.97 to 1.09. All settings that carry information from earlier images, such as anti-aliasing over time and motion blur, are switched off, since a single image must not reveal the motion. The encoders, the predictors and the evaluation are the same as for the recorded camera images. The ceilings on the recorded later frames are 0.97 to 1.01.

\paragraph{Noise in a part of the data.} To determine how much of the training data has to contain noise, we train 140 further predictors on data where only a share of the drives contains noise of 2.14\,m/s$^2$, for the replay of highD and for our simulator. The other drives do not contain any noise, and the number of transitions is always 100k. The encoders are trained without noise, and their mean ceilings are 0.91 and 0.92 for highD, and 0.92 and 0.79 for our simulator, at one and five steps. Therefore, the effect with noise in every drive of our simulator is higher than in Table~\ref{tab:effect}, where the encoder is also trained on noise. With three frames and the previous actions, it is 1.08 after one step and 0.80 after five steps.

\begin{figure}[!htb]
\centering
\includegraphics[width=\linewidth]{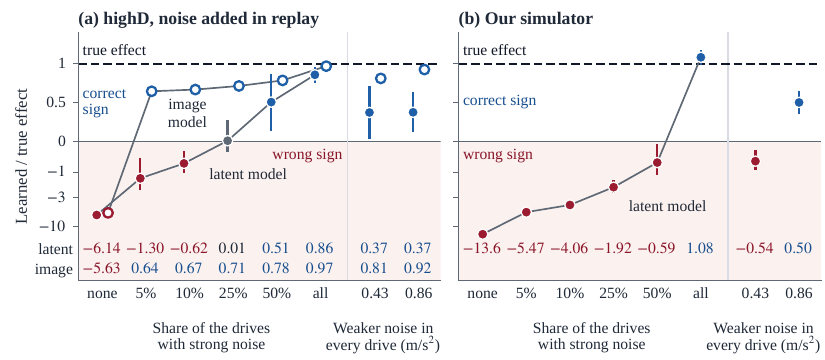}
\caption{Learned effect after one step when only a share of the drives contains strong noise (2.14\,m/s$^2$), and when every drive contains weaker noise (0.43 or 0.86\,m/s$^2$). The models receive three frames and the previous actions (mean and 95\% interval over 5 seeds). Filled points show the latent model, and open points the image model. At the same amount of noise, the points of the two are moved apart. Gray indicates that the interval includes zero, and intervals that are not visible are shorter than their points. The vertical axis is linear above zero and compressed below.}
\label{fig:noiseshare}
\end{figure}

We fixed beforehand that the one-step effect with noise in 10\% of the drives, three frames and the previous actions decides whether a small share is sufficient, which is not the case ($-0.62$ for highD and $-4.06$ for our simulator). As shown in Fig.~\ref{fig:noiseshare}, a larger share increases the effect, but the smallest share with a positive effect is 50\% of the drives for highD, and all of them for our simulator.

After five steps, a smaller share is sufficient, \ie, 10\% of the drives for highD ($0.15 \pm 0.04$) and 50\% of them for our simulator ($0.39 \pm 0.07$). With three frames alone, the one-step effect is positive from 25\% of the drives for highD ($0.26 \pm 0.17$), but only with all of them for our simulator ($0.80 \pm 0.16$). When the drives with noise are sampled more often, such that they make up half of each batch, 10\% of the drives is sufficient for highD with three frames alone, but not with the previous actions or in our simulator. A share of 5\% is not sufficient in any of these cases. When the noise is instead added to 10\% of the steps of every drive on highD, the effect is not significantly positive either ($-0.42 \pm 0.47$).

Since noise of 0.43\,m/s$^2$ in every drive is sufficient on highD, we also train 20 predictors with weaker noise in every drive of our simulator (post-hoc). The sign is correct with 0.86\,m/s$^2$, but not with 0.43\,m/s$^2$. After one step, the effect with 0.43\,m/s$^2$ in every drive is higher than with strong noise in 25\% of the drives, and with 0.86\,m/s$^2$ higher than with strong noise in 50\% of them, although the mean variance of the noise is lower in both cases. On highD, the sign is also correct with 0.86\,m/s$^2$, but the effect after one step is not higher than with 0.43\,m/s$^2$ (0.37 for both).

\paragraph{Cost of the noise.} Since the noise changes how the car drives during data collection, we also measure how often it brakes hard or comes close to a collision. For this, we use all 6{,}625 training drives of five seeds for each level of noise in our simulator, which does not contain a safety filter. The car brakes harder than 3\,m/s$^2$ in 0.14\% of the steps without noise, 0.21\% with noise of 0.86\,m/s$^2$ (an increase of 0.07 [0.06, 0.08] percentage points) and 7.6\% with noise of 2.14\,m/s$^2$. The share of drives in which it comes closer than 1.5\,s to a collision with the car ahead does not increase, with 0.57\%, 0.57\% and 0.53\%, respectively. However, the driving becomes less comfortable, as the acceleration changes by 1.98\,m/s$^3$ from step to step with noise of 0.86\,m/s$^2$, compared to 0.09\,m/s$^3$ without noise. These values hold for simulated traffic that reacts to the car, and do not show that the noise is safe on a road.

\paragraph{Noise with a single frame.} Eq.~\eqref{eq:closedloop} holds in steady state. In the linear fits, the reaction to a change in the closing speed has a time constant of 17.7\,s for highD and 3.8\,s for NGSIM, whereas the average episode lasts about 10\,s for highD and 14\,s for NGSIM. When we simulate the noise alone with these reactions (post-hoc), the learned effect of a linear model with a single frame is 0.57 times the true effect over an episode for highD and 0.13 for NGSIM, and it approaches zero for long episodes (0.04 and 0.01 after 200\,s).

To test this explanation, we exchange the fitted reactions of the two datasets, while the recorded driving remains the same (post-hoc, 5 seeds for each setting). With the reaction of the drivers on NGSIM, the one-step effect of the image model on highD decreases from $0.42 \pm 0.06$ to $0.00 \pm 0.02$. With the reaction of those on highD, it increases from $0.10 \pm 0.03$ to $0.45 \pm 0.05$ on NGSIM. For the latent model, it increases from $-0.01 \pm 0.09$ to $0.17 \pm 0.13$ on NGSIM, while the decrease on highD from $0.36 \pm 0.17$ to $0.01 \pm 0.20$ is not significant over 5 seeds (difference $-0.35 \pm 0.36$). Hence, the effect near zero on NGSIM results from the faster reaction fitted to its drivers. As more episodes end early with the slower reaction, these models on NGSIM are trained on 98.5k to 99k instead of 100k transitions.

\section{World model that generates images}
\label{app:images}

Our other world models predict latents, from which the gap is read by a probe. To study whether the effect is also reversed for a model that generates images, as done by several world models for driving~\cite{gao2024vista,russell2025gaia2}, we train a further model that generates the next image from the current image, or from the last three images, and the action. The model is trained from scratch without a pretrained or frozen part, and the gap is measured directly in the generated images. Therefore, neither the encoder nor the probe can cause the sign of its effect.

\subsection{Model and measurement}

\paragraph{Model.} The model is trained with flow matching~\cite{lipman2023flow}, which is closely related to the diffusion models used for world modeling~\cite{alonso2024diamond}. This allows the model to represent several possible next images, whereas a single predicted image would blur the car ahead when its speed is hidden. The network is a convolutional network with attention at the lowest resolution and 11.2\,M parameters, which receives the noisy next image together with the given images, the actions and the noise level, and estimates the next image using the scaling of Karras et al.~\cite{karras2022elucidating}. It is trained on the same transitions as our main models for 20k steps, with a batch size of 128 and a learning rate of $3\times10^{-4}$, and the weights are averaged over the training steps. Each image is generated in 16 steps, starting from random noise. For multiple steps, the generated images are used as the inputs of the next step.

\paragraph{Measurement.} The images show the cars from above, such that the gap is given by the distance between the front of the ego car and the rear of the next car in its lane. On the real frames after the alternatives, the effect measured in this way is 0.99 to 1.02 times the true effect at one and five steps, for both the simulator and highD. Since the true change after one step is less than one pixel, all alternatives of a test state use the same random noise, and the change in the gap is averaged over 8 draws of the noise. A gap that changes by more than 8\,m within one step belongs to another car, and is excluded. On NGSIM, a close car beside the center of the lane is sometimes skipped, such that the gap in the real later images differs by more than 50\,cm from the true one in 11 to 19 of the 300 test states of each seed. These states are excluded for the image model, which does not change any mean effect by more than 0.01 (0.06 in Table~\ref{tab:highdcause}).

\paragraph{Choice of the model.} The network, the number of training steps and the number of generation steps, which are the same for highD, were fixed using four preliminary models on a separate seed of the simulator, based only on how well the generated change in the gap follows the real one for the actions that were executed in validation drives. These models explain 0.83 and 0.16 of the variance of this change with a single frame, for expert-only data and noise, respectively, and 0.99 with three frames and the previous actions for both. These values are corrected for the scatter that remains in the average of 8 draws. A regression that receives the same inputs as numbers explains 0.70, 0.09, 0.82 and 0.85.

\subsection{Results}

\paragraph{Learned effect.} With a single frame, the image model also learns the wrong sign, while noise together with three frames and the previous actions corrects it (Tables~\ref{tab:effect}, \ref{tab:recorded} and~\ref{tab:recordedfull}). Before reading any effect, we required that at least 90\% of the generated gaps can be measured, and that the model explains at least half as much of the variance of the change for the executed actions as the regression. This holds for all 15 settings with 5 models each, and for the 9 settings with NGSIM or exchanged reactions that we added later. We fixed four comparisons beforehand, which show that the effect with a single frame is below zero for expert-only data and for highD, and that the effect with noise, three frames and the previous actions is above zero for both. Since the correct sign with expert-only data and three frames differs from the latent model, we study its reason below.

\paragraph{Size of the model.} To study whether these results depend on the size of the image model, we later added models with 44.2\,M and 175.8\,M parameters, which are 4 and 16 times as many as above, and trained them on the same data and for the same number of steps. As shown in Table~\ref{tab:imagesize}, the effect with a single frame remains reversed for both sizes, while noise together with three frames and the previous actions corrects the sign. The four comparisons that we fixed beforehand also hold for both sizes (Holm $p < 10^{-4}$). On highD without noise, the effect with the previous actions remains reversed after one step as well, but is positive after five steps for the largest model. With three frames alone, the sign is correct for both sizes, as for the smaller model. However, the largest model only learns 0.39 times the true effect after one step from expert data in the simulator, compared to 0.83 and 1.05 for the smaller ones, although its training loss is the lowest. Hence, a better fit to the driving of the expert does not imply a more accurate effect. Since the smaller models were not trained with the lower learning rate of this model, we cannot separate the influence of the size from that of the learning rate here.

\paragraph{Learning rate of the largest model.} The learning rate of the other models is too high for the largest one, since the training of all nine models in a first round, which covers three of the five groups of highD recordings, became unstable. We therefore compared eight learning rates on a separate seed of the simulator, based only on the loss and the accuracy for the executed actions, and trained all models in Table~\ref{tab:imagesize} with a rate of $3.5\times10^{-5}$. The signs after one step are the same in both rounds. However, the reversed effect with the previous actions was stronger in the first round ($-6.80 \pm 2.36$), although the accuracy for the executed actions is the same. Hence, this accuracy does not show which effect a model has learned.

\begin{table}[!htb]
\centering
\caption{Learned effect of larger image models (AER, mean $\pm$ 95\% interval over 5 models). Noise is at the highest level (2.14\,m/s$^2$). The colors are those of Table~\ref{tab:alleffects}.}
\label{tab:imagesize}
\small
\setlength{\tabcolsep}{4pt}
\medmuskip=1mu
\begin{tabular}{@{}lcccc}
\toprule
& \multicolumn{2}{c}{44.2\,M parameters} & \multicolumn{2}{c}{175.8\,M parameters} \\
\cmidrule(lr){2-3} \cmidrule(l){4-5}
Data and input & 1 step & 5 steps & 1 step & 5 steps \\
\midrule
Expert, single frame & \cellcolor{wrongsign}$-13.44 \pm 1.45$ & \cellcolor{wrongsign}$-2.32 \pm 0.19$ & \cellcolor{wrongsign}$-18.01 \pm 0.95$ & \cellcolor{wrongsign}$-3.12 \pm 0.17$ \\
Expert, three frames & \cellcolor{rightsign}$\leftpad+1.05 \pm 0.09$ & \cellcolor{rightsign}$+0.78 \pm 0.05$ & \cellcolor{rightsign}$\leftpad+0.39 \pm 0.10$ & \cellcolor{rightsign}$+0.28 \pm 0.07$ \\
Noise, three frames and actions & \cellcolor{rightsign}$\leftpad+1.05 \pm 0.01$ & \cellcolor{rightsign}$+1.00 \pm 0.01$ & \cellcolor{rightsign}$\leftpad+1.06 \pm 0.00$ & \cellcolor{rightsign}$+1.01 \pm 0.00$ \\
highD, single frame & \cellcolor{wrongsign}$\leftpad-5.18 \pm 0.70$ & \cellcolor{wrongsign}$-1.00 \pm 0.14$ & \cellcolor{wrongsign}$\leftpad-5.95 \pm 0.49$ & \cellcolor{wrongsign}$-1.14 \pm 0.08$ \\
highD, three frames & \cellcolor{rightsign}$\leftpad+1.11 \pm 0.09$ & \cellcolor{rightsign}$+0.70 \pm 0.05$ & \cellcolor{rightsign}$\leftpad+1.17 \pm 0.02$ & \cellcolor{rightsign}$+0.75 \pm 0.01$ \\
highD, three frames and actions & \cellcolor{wrongsign}$\leftpad-5.85 \pm 1.16$ & $-0.03 \pm 0.11$ & \cellcolor{wrongsign}$\leftpad-2.39 \pm 1.01$ & \cellcolor{rightsign}$+0.41 \pm 0.13$ \\
highD, noise, three frames and actions & \cellcolor{rightsign}$\leftpad+0.94 \pm 0.03$ & \cellcolor{rightsign}$+0.94 \pm 0.04$ & \cellcolor{rightsign}$\leftpad+0.98 \pm 0.02$ & \cellcolor{rightsign}$+0.98 \pm 0.01$ \\
\bottomrule
\end{tabular}
\end{table}

\paragraph{Amount of noise.} On highD, less noise is sufficient for the image model than for the latent model (Appendix~\ref{app:replay}). To study this, we later added 30 models with 11.2\,M parameters, three frames and the previous actions. As shown in Fig.~\ref{fig:noiseshare}(a), the sign is already correct when 5\% of the drives contain noise of 2.14\,m/s$^2$, with $0.64 \pm 0.03$ after one step and $0.74 \pm 0.02$ after five steps. The effect increases with this share, to $0.78 \pm 0.01$ and $0.84 \pm 0.02$ for 50\% of the drives. With noise of 0.43\,m/s$^2$ in every drive, it is $0.81 \pm 0.02$ after both one and five steps, although the mean variance of the noise is lower than for any of these shares. With 0.86\,m/s$^2$, it is $0.92 \pm 0.01$ and $0.91 \pm 0.01$. Since these models only differ in the noise, they do not show why less of it is sufficient for the image model.

\paragraph{Steering.} We also measure the effect of the steering on the sideways position of the car in the simulator. With expert-only data, the image model learns almost no effect of the steering for all inputs (at most 0.02 times the true effect), although it learns the effect of the acceleration from three frames. With noise, the effect after one step is 1.48 to 1.57. One reason for values above 1 is that the expert steers back within a step, whereas the steering is held for the alternatives. For the acceleration, this difference is small, since the mean acceleration of a step moves the car 0.99 to 1.05 times as far in the training data as an acceleration that is held. After five steps, the effect is 0.67 to 1.07 with noise, and not different from zero with bursts.

\subsection{Correct sign without noise}

\paragraph{Expert data.} The acceleration of the expert mainly depends on the car ahead, whereas the images also show other cars, for which an action has the same effect on the distance. To study whether the image model learns the correct sign from them, we draw the images again from the states of the simulator with only the car ahead, and train the model with three frames and the previous actions (post-hoc, 5 seeds for each setting). As shown in Table~\ref{tab:cause}, the effect with expert-only data is then reversed, although the positions in the images are exact, whereas it remains correct with noise. Hence, the correct sign depends on the other cars.

We also add an independent error to the position of every other car in each input frame. An error of 10\,cm alone does not change the effect significantly ($-0.41 \pm 1.02$), but one of the five models then learns the wrong sign. With an error of 50\,cm, the effect is reversed although all cars are shown, whereas it remains correct with noise. Therefore, the image model only learns the correct sign from expert-only data when the images show the other cars and their positions are accurate.

With an error of 50\,cm and only the car ahead, the model trained with noise misses our limit for the accuracy, since it explains 0.49 times as much of the variance as the regression instead of at least 0.5. We therefore trained all models with this error for 40k instead of 20k steps, which did not change this value, and a larger network did not improve it either. Its effect is given in gray in Table~\ref{tab:cause} and is not interpreted. After 20k steps, the effects with this error have the same signs.

\begin{table}[!htb]
\centering
\caption{Learned effect of the image model after one step for images with all cars or only the car ahead (AER, mean $\pm$ 95\% interval over 5 seeds). The model receives three frames and the previous actions. The colors are those of Table~\ref{tab:alleffects}. Gray: the accuracy of the model is below our limit.}
\label{tab:cause}
\small
\medmuskip=1mu
\begin{tabular}{@{}llcc}
\toprule
Cars in the images & Error of the positions & Expert & Noise \\
\midrule
All & none & \cellcolor{rightsign}$\leftpad+0.87 \pm 0.16$ & \cellcolor{rightsign}$+1.05 \pm 0.01$ \\
All & 10\,cm & $\leftpad+0.47 \pm 0.97$ & \cellcolor{rightsign}$+1.05 \pm 0.01$ \\
All & 50\,cm & \cellcolor{wrongsign}$-10.72 \pm 2.90$ & \cellcolor{rightsign}$+0.84 \pm 0.05$ \\
Only the car ahead & none & \cellcolor{wrongsign}$\leftpad-8.59 \pm 0.40$ & \cellcolor{rightsign}$+1.02 \pm 0.01$ \\
Only the car ahead & 10\,cm & \cellcolor{wrongsign}$-10.49 \pm 1.65$ & \cellcolor{rightsign}$+1.00 \pm 0.02$ \\
Only the car ahead & 50\,cm & \cellcolor{wrongsign}$-12.58 \pm 1.88$ & \textcolor{probefail}{$+0.60 \pm 0.03$} \\
\bottomrule
\end{tabular}
\end{table}

\paragraph{highD.} With three frames alone, the image model also learns the correct sign on highD. To study its reason, we change the training data in three ways (post-hoc, 5 seeds for each setting). Since the recorded positions and accelerations do not agree exactly, we first compute the positions again from the accelerations. As shown in Table~\ref{tab:highdcause}, the sign remains correct, such that only a part of the effect of 1.21 results from the recording. Unlike with the expert data of our simulator, it also remains correct when the images only show the car ahead. Finally, we replace the driver by one that only reacts to the gap and the closing speed, using a linear fit to all recorded drivers. The effect is then reversed, with and without the other cars. Hence, the correct sign depends on the variation of the recorded drivers, whose actions differ for the same visible motion.

The acceleration of the driver that only reacts varies by 0.12\,m/s$^2$ (standard deviation), compared to 0.35\,m/s$^2$ for the recorded drivers. When it is changed by up to 1\,m/s$^2$, less than 90\% of the generated gaps can therefore be measured, and training for 40k instead of 20k steps did not increase this share. We thus also use changes of up to 0.25\,m/s$^2$, for which it is above 90\%. Since three frames determine the actions of this driver almost completely, we only interpret the sign of its effect and not the size.

An independent error of 20\,cm in the positions, as added in the simulator above, does not change the sign either. With an error of 50\,cm, the effect is reversed, but the accuracy of the model is below our limit, also after 40k steps.

\begin{table}[!htb]
\centering
\caption{Learned effect of the image model with three frames after one step for changed training data of highD and NGSIM (AER, mean $\pm$ 95\% interval over 5 seeds). On NGSIM, the positions are computed again from the accelerations in all rows, and the added changes are the difference between the recorded and the smoothed accelerations. All settings on NGSIM reach our limits for the accuracy. The last two columns differ in the largest change of the acceleration in the test. The colors are those of Table~\ref{tab:alleffects}. Gray: less than 90\% of the generated gaps can be measured, or the accuracy of the model is below our limit.}
\label{tab:highdcause}
\small
\medmuskip=1mu
\begin{tabular}{@{}llcc}
\toprule
Training data & Cars in the images & Up to 1\,m/s$^2$ & Up to 0.25\,m/s$^2$ \\
\midrule
\multicolumn{4}{@{}l}{\emph{highD}} \\
Positions computed again & All & \cellcolor{rightsign}$\leftpad+1.01 \pm 0.02$ & \cellcolor{rightsign}$\leftpad+0.92 \pm 0.04$ \\
Positions computed again & Only the car ahead & \cellcolor{rightsign}$\leftpad+0.89 \pm 0.05$ & \cellcolor{rightsign}$\leftpad+0.83 \pm 0.02$ \\
Position error of 20\,cm & All & \cellcolor{rightsign}$\leftpad+1.12 \pm 0.03$ & \cellcolor{rightsign}$\leftpad+0.94 \pm 0.05$ \\
Position error of 50\,cm & All & \textcolor{probefail}{$\leftpad-0.89 \pm 0.19$} & \textcolor{probefail}{$\leftpad-1.40 \pm 0.23$} \\
Driver that only reacts & All & \textcolor{probefail}{$\leftpad-4.64 \pm 1.46$} & \cellcolor{wrongsign}$\leftpad-6.33 \pm 1.70$ \\
Driver that only reacts & Only the car ahead & \textcolor{probefail}{$-32.50 \pm 8.59$} & \cellcolor{wrongsign}$-67.77 \pm 4.61$ \\
\addlinespace[4pt]
\multicolumn{4}{@{}l}{\emph{NGSIM}} \\
Positions computed again & All & \cellcolor{rightsign}$\leftpad+0.86 \pm 0.02$ & \cellcolor{rightsign}$\leftpad+0.90 \pm 0.07$ \\
Positions computed again & Only the car ahead & \cellcolor{rightsign}$\leftpad+0.73 \pm 0.04$ & \cellcolor{rightsign}$\leftpad+0.74 \pm 0.08$ \\
Smoothed accelerations & All & \cellcolor{rightsign}$\leftpad+1.05 \pm 0.06$ & \cellcolor{rightsign}$\leftpad+1.02 \pm 0.10$ \\
Smoothed accelerations & Only the car ahead & $\leftpad+0.03 \pm 0.14$ & $\leftpad+0.08 \pm 0.10$ \\
Driver that only reacts & All & $\leftpad-0.39 \pm 0.95$ & \cellcolor{wrongsign}$\leftpad-2.17 \pm 1.26$ \\
Driver that only reacts, added changes & All & \cellcolor{rightsign}$\leftpad+0.69 \pm 0.02$ & \cellcolor{rightsign}$\leftpad+0.69 \pm 0.03$ \\
\bottomrule
\end{tabular}
\end{table}

\paragraph{NGSIM.} On NGSIM, the image model also learns the correct sign with three frames, with and without the previous actions. The part of the acceleration that three frames do not explain lasts for seconds on highD, with a correlation of 0.67 after 2\,s, but changes from step to step on NGSIM ($-0.03$ after 0.5\,s). There, it can therefore largely result from errors of the recorded accelerations. To study whether the image model learns the correct sign from these changes, we remove them by smoothing the accelerations (post-hoc, 5 seeds for each setting). For this, we use Gaussian weights with a standard deviation of 1\,s, which is chosen such that the unexplained part lasts as long as on highD. As on highD, we compute the positions again from the accelerations, where an episode ends before the car touches another vehicle and after at most 12\,s. Since the training data then differ from the recording even without smoothing, the effect with the previous actions is $0.90 \pm 0.03$ after one step and $0.85 \pm 0.01$ after five steps, compared to 0.94 and 1.00 for the recorded positions (Tables~\ref{tab:recorded} and~\ref{tab:recordedfull}). With smoothing, this effect is reversed after one step ($-0.98 \pm 0.20$), as on highD, whereas it remains positive after five steps ($0.28 \pm 0.09$). With three frames alone, the sign remains correct (Table~\ref{tab:highdcause}). Since the other cars are the reason for the correct sign in our simulator, we also draw the images with only the car ahead, for which the effect with the smoothed accelerations is not different from zero. This agrees with the regression, which only receives the car ahead ($-0.04$ with the smoothed accelerations and 0.72 without smoothing). Hence, the slower variation of the accelerations is only sufficient for the correct sign when the images show all cars, unlike on highD.

For a driver that only reacts to the gap and the closing speed, the effect is reversed when its acceleration is changed by up to 0.25\,m/s$^2$. With up to 1\,m/s$^2$, it is not different from zero, since the sign is correct for the strongest acceleration, which this driver rarely chooses. When we add the changes from step to step to its accelerations, the sign is correct, such that they are sufficient without the slower variation. However, since we cannot determine whether they result from errors of the recording or from the drivers, we do not attribute the correct sign on NGSIM to the drivers.

\paragraph{Accuracy of the motion.} To study how accurately the motion has to be known, we regress the change in the distance to the car ahead on the action for all training drives of the simulator, given the distances in three frames, to which we add independent errors. Instead of boosted trees, we use a small network (two hidden layers of 64 units, trained for up to 40 epochs). With expert-only data, the effect is 0.50, 0.39 and $-4.75$ times the true effect for errors of 0, 0.05 and 0.5\,m, respectively. With noise, it is 0.93, 0.90 and 0.56. The boosted trees in Table~\ref{tab:datalimit} result in a negative effect for expert-only data, since they only resolve the differences between the positions coarsely. When the previous actions are also given, the sign for exact distances depends on the moments that are included, with 1.27 for all moments and $-0.94$ for those in which the car ahead remains the same (linear regression). For comparison, the image model predicts the change in the gap for the executed actions with an error of 0.06 to 0.19\,m, whereas the probe reads it from the latents of the real next frames of the usual model with an error of 0.48\,m.

\section{Further sensors and training data}
\label{app:sensors}

\begin{table}[!t]
\centering
\caption{Results of the further models, shown as the mean over 3 seeds, with the lowest and highest seed in brackets for the AER of the gap. The ceiling is the AER of the probe on the real frames after each alternative, and the learned effect cannot be read reliably when it is far from 1. Speed refers to the ego speed, and acc.\ only to noise on the acceleration alone.}
\label{tab:further}
\footnotesize
\setlength{\tabcolsep}{1.35pt}
\begin{tabular}{@{}l@{\hspace{5pt}}lcccccc@{}}
\toprule
 & & \multicolumn{2}{c}{Probe $R^2$} & \multicolumn{2}{c}{1 step} & \multicolumn{2}{c}{5 steps} \\
\cmidrule(lr){3-4} \cmidrule(lr){5-6} \cmidrule(l){7-8}
Sensor & Training data & Speed & Gap & Ceiling & AER & Ceiling & AER \\
\midrule
\multicolumn{8}{@{}l}{\emph{Main models, same seeds}} \\
Sharp & Expert only & 0.65 & 0.72 & 0.86 & $-$15.5 [$-$16.5, $-$14.0] & 0.73 & $-$2.57 [$-$2.77, $-$2.22] \\
 & Noise, 2.14\,m/s\smash{$^2$} & 0.56 & 0.68 & 0.67 & $-$0.21 [$-$0.24, $-$0.17] & 0.79 & $-$0.03 [$-$0.04, $-$0.03] \\
 & Bursts, 2.14\,m/s\smash{$^2$} & 0.61 & 0.72 & 0.80 & 0.35 [0.28, 0.40] & 0.87 & 0.10 [0.08, 0.12] \\
40\,ms exposure & Expert only & 0.80 & 0.72 & 1.24 & $-$16.4 [$-$17.7, $-$15.5] & 0.68 & $-$2.64 [$-$2.68, $-$2.59] \\
 & Noise, 2.14\,m/s\smash{$^2$} & 0.92 & 0.65 & $-$5.70 & $-$6.52 [$-$8.06, $-$4.91] & $-$0.86 & $-$0.98 [$-$1.26, $-$0.72] \\
100\,ms exposure & Expert only & 0.89 & 0.58 & $-$7.16 & $-$14.3 [$-$14.7, $-$14.1] & $-$1.10 & $-$2.63 [$-$2.70, $-$2.57] \\
 & Noise, 2.14\,m/s\smash{$^2$} & 0.93 & 0.57 & $-$10.7 & $-$11.2 [$-$13.4, $-$9.39] & $-$2.15 & $-$1.94 [$-$2.64, $-$1.55] \\
History & Expert only & 0.96 & 0.61 & $-$13.4 & $-$21.1 [$-$25.8, $-$16.7] & $-$2.08 & $-$2.50 [$-$2.80, $-$1.96] \\
 & Noise, 2.14\,m/s\smash{$^2$} & 0.98 & 0.58 & $-$14.1 & $-$13.4 [$-$15.0, $-$11.0] & $-$2.92 & $-$2.48 [$-$2.96, $-$1.73] \\
\addlinespace[4pt]
\multicolumn{8}{@{}l}{\emph{Further data}} \\
Sharp & Bursts, 0.43\,m/s\smash{$^2$} & 0.63 & 0.73 & 0.83 & $-$3.16 [$-$4.21, $-$2.59] & 0.74 & $-$0.58 [$-$0.65, $-$0.52] \\
 & Bursts, 0.86\,m/s\smash{$^2$} & 0.64 & 0.72 & 0.79 & $-$0.59 [$-$0.84, $-$0.33] & 0.79 & $-$0.06 [$-$0.10, $-$0.04] \\
 & Expert, $2\times$ data & 0.65 & 0.73 & 0.84 & $-$15.2 [$-$16.3, $-$14.3] & 0.69 & $-$2.56 [$-$2.75, $-$2.46] \\
 & Noise, $2\times$ data & 0.56 & 0.67 & 0.72 & $-$0.15 [$-$0.17, $-$0.14] & 0.84 & $-$0.03 [$-$0.03, $-$0.02] \\
 & Noise, acc.\ only & 0.62 & 0.67 & 0.82 & $-$0.07 [$-$0.20, 0.11] & 0.62 & $-$0.02 [$-$0.03, $-$0.01] \\
\bottomrule
\end{tabular}
\end{table}

\paragraph{Sensors.} To study whether motion within a single observation corrects the effect, we also train models with other sensors. The sharp sensor of our main results provides an instantaneous frame, while the exposure sensors integrate light over 20, 40 or 100\,ms, such that the cars blur according to their absolute speed. The history sensor stacks three sharp frames, 0.08\,s apart, in a single observation, in contrast to the predictor with three frames in Sec.~\ref{sec:setup:sensors}, which receives a separate latent for each frame. To separate the speed information in the blur from the blur itself, we also use a shuffled version of the 40\,ms sensor, where the streak of each car is drawn using the speeds of another scene. The constant blur, which has the mean length of the blur of this sensor, was intended as a control without velocity, but is not used as one, since ego speed can be read from it as accurately as from the 40\,ms exposure.

The $R^2$ of the ego-speed probe increases with the exposure time, but not for the shuffled streaks. While these sensors therefore provide speed, the gap probe does not allow us to determine whether they also correct the action effect. With history, including two frames only, twice the data and noise on the acceleration alone, the probe ceiling is negative, as well as for the exposure sensors at the highest level of noise (Table~\ref{tab:further}). The results for the settings that are not part of Table~\ref{tab:further} are provided along with our code (Appendix~\ref{app:implementation}). When the latent contains ego speed, the gap probe partly relies on it, since the two are correlated in expert driving ($r = 0.64$--0.70), whereas a held acceleration changes them in opposite directions. This limitation was known before training these models. Three alternative probes that were designed to ignore ego speed did not resolve it, neither in the preliminary runs nor in a post-hoc analysis of 48 sharp and history models. When ego speed is used as the target instead, the sharp models also give a positive effect, such that this target does not test the bias of Sec.~\ref{sec:theory}. In contrast, the improvement of bursts over noise on sharp frames is positive with all probes (Holm $p \le 2.1\times10^{-6}$).

With expert-only data, the one-step effect is also reversed for the exposures of 20 and 40\,ms, the constant blur and the shuffled streaks, whose ceilings are above our limit. With noise, this only applies to the shuffled streaks, where the effect is similar to that of sharp frames.

\begin{table}[!t]
\centering
\caption{Statistical comparisons in the simulator, paired by seed. In the upper part, the AER refers to the gap to the car ahead after five steps, except for the last two rows, which refer to one step. For the noise levels, the estimate is given as the range of the level means, and $p$ tests whether any level is above zero (with Bonferroni correction over the levels). The two $p$ values marked with $^\dagger$ are corrected together, and the others of the upper part form a second set. $^\ddagger$First attempt on highD, for which the probe ceiling is below our limit, and the result is not interpreted. The score $S$ is defined in the text.}
\label{tab:results}
\footnotesize
\setlength{\tabcolsep}{3pt}
\begin{tabular}{@{}p{0.485\linewidth}ccc@{}}
\toprule
Quantity & Estimate [95\% CI] & $p$ (Holm) & Seeds \\
\midrule
\multicolumn{4}{@{}l}{\emph{Wrong sign with expert data and noise, single frame}} \\
$-$ sharp AER, expert only & 2.40 [2.03, 2.77] & $4.2\times10^{-6}$ & 8 \\
Sharp AER, any level above zero (incl.\ no noise) & $-$2.40 to $-$0.0281 & 1.0 & 3 or 8 \\
Sharp AER, noise at 0.43\,m/s\smash{$^2$} $-$ matched variance & 0.278 [$-$0.406, 0.963] & 0.44 & 3 \\
\addlinespace[4pt]
\multicolumn{4}{@{}l}{\emph{Correction with bursts}} \\
Sharp AER, bursts $-$ noise, highest level & 0.134 [0.121, 0.146] & $3.8\times10^{-8}$\,$^\dagger$ & 8 \\
Sharp AER, bursts & 0.106 [0.0929, 0.119] & $9.3\times10^{-7}$ & 8 \\
\addlinespace[4pt]
\multicolumn{4}{@{}l}{\emph{Role of the sensor}} \\
Sharp and history, (i) $0.5 -$ sharp AER, highest level & 0.528 [0.521, 0.535] & \multirow{3}{*}{1.0\,$^\dagger$} & \multirow{3}{*}{8} \\
\quad (ii) history $S$, highest level $-$ expert only & 0 [0, 0] & & \\
\quad (iii) history $S$, highest level $- 0.5$ & $-$0.500 [$-$0.500, $-$0.500] & & \\
Error $|1 - \mathrm{AER}|$, sharp $-$ history, bursts & $-$2.37 [$-$2.63, $-$2.12] & 1.0 & 8 \\
History $S$, noise at 0.43\,m/s\smash{$^2$} $-$ matched variance & 0 [0, 0] & 1.0 & 3 \\
\addlinespace[4pt]
\multicolumn{4}{@{}l}{\emph{Scores that rate training data}} \\
Learned effect vs least-squares estimate & $r_\mathrm{s}=0.26$ & 0.025 & 99 models \\
Learned effect vs action influence & $r_\mathrm{s}=-0.91$ $[-0.97, -0.79]$ & $6.0\times10^{-4}$ & 25 models \\
\midrule
\multicolumn{4}{@{}l}{\emph{Further sensors and training data, corrected together}} \\
$R^2$ of ego speed, trend with the exposure time & 0.65 to 0.89 & 0.0022 & 3 \\
40\,ms exposure $-$ constant blur, highest level, 5 steps & 0.036 [$-$1.04, 1.11] & 0.45 & 3 \\
Sharp AER, trend with the level of the bursts, 5 steps & $r_\mathrm{s}=0.95$ & 0.0022 & 9 models \\
\addlinespace[4pt]
\multicolumn{4}{@{}l}{\emph{Added experiments, corrected separately for each group}} \\
Independent bursts $-$ bursts, 1 step & 0.25 [$-$0.27, 0.78] & 0.13 & 5 \\
Speeds $-$ no speeds, expert only, 1 step & 11.2 [7.89, 14.4] & 0.0010 & 5 \\
Speeds $-$ no speeds, independent bursts, 5 steps & 0.39 [0.18, 0.60] & 0.0069 & 5 \\
\addlinespace[3pt]
Three frames + actions, bursts $-$ expert only, 1 step & 14.4 [12.2, 16.7] & $1.0\times10^{-4}$ & 5 \\
Bursts $-$ random driving, 1 step (two-sided) & 4.18 [3.65, 4.71] & $1.0\times10^{-4}$ & 5 \\
$-$ AER for highD with a single frame, 1 step$^\ddagger$ & 1.84 [0.05, 3.64] & 0.047 & 5 \\
Speeds $-$ no speeds for highD, 1 step$^\ddagger$ & $-$1.18 [$-$5.55, 3.18] & 0.75 & 5 \\
\addlinespace[3pt]
Noise at 2.14\,m/s\smash{$^2$}, speeds $-$ no speeds, 1 step & 0.70 [0.58, 0.81] & $3.6\times10^{-5}$ & 5 \\
\addlinespace[3pt]
Noise, past frames $-$ previous actions, 1 step & 0.42 [0.27, 0.58] & $8.3\times10^{-4}$ & 5 \\
Bursts, past frames only $-$ both inputs, 5 steps & 0.56 [0.39, 0.72] & $7.8\times10^{-4}$ & 5 \\
\bottomrule
\end{tabular}
\end{table}

\paragraph{Further training data.} As shown in Table~\ref{tab:further}, doubling the training data results in a similar effect as the original amount for sharp frames, which agrees with the bias being independent of the amount of data. At the two lower levels, the bursts are below the threshold of Sec.~\ref{sec:theory:bursts}, and the learned effect has the wrong sign for all 3 seeds, both at one step and at five steps. When the noise is only added to the acceleration, the one-step AER for sharp frames is negative on average, but positive for one of the 3 seeds. For TI-JEPA~\cite{zhang2026frozen}, which computes a motion code from three frames, the one-step AER is positive. However, we do not draw any conclusion from it, since the gap probe only achieves an $R^2$ of 0.26--0.43 on its latents, which is below our limit of 0.5.

\raggedbottom %
\section{Statistical comparisons}
\label{app:tests}

Table~\ref{tab:results} lists the statistical comparisons on the 105 main models, the further models and the added experiments in the simulator, except for the image model and the other drivers (Appendices~\ref{app:images} and~\ref{app:drivers}). They were all fixed before training the corresponding models, and no model was removed from them. The $p$ values are obtained from one-sided $t$-tests over the seeds for whether the estimate is above zero, confirmed with exact sign-flip permutation tests for the main models, from Page's trend test for the exposure time, and from Spearman's rank correlation $r_\mathrm{s}$ over the models for the level of the bursts and the scores that rate training data. They are corrected using Holm's method at a level of 0.05.

The comparison of sharp and history requires all three of its parts to hold, \ie, at the highest level, the sharp AER is below 0.5, the history score is higher than for expert-only data, and the history score is above 0.5, where the score is given by $S = \max(0, 1 - |1 - \mathrm{AER}|)$. Only the first part holds, since the history scores are clipped to 0 due to the failure of the probe (Appendix~\ref{app:sensors}). For ego speed, history increases the $R^2$ by at least 0.30 over sharp frames, to at least 0.6, for 7 of the 8 seeds on expert-only data and for all 8 seeds at the highest level.

The bias also affects scores that rate training data based on the influence of its actions~\cite{bateman2026aim}. For the 25 models that are trained on single frames of expert data with or without noise, a Gaussian estimate of the action influence $I(a; z' \mid z)$, \ie, how much the action $a$ reveals about the next latent $z'$ given the current latent $z$, decreases as the learned effect improves (Table~\ref{tab:results}). A least-squares estimate of the effect from the latents does not track the learned effect either, as its correlation is well below the value of 0.7 that we had required.

\section{Broader impact}
\label{app:impact}

A world model with a reversed action effect can lead a planner to select the opposite of the required action (Appendix~\ref{app:planning}), while its predictions still appear accurate on expert data. Our analysis helps to identify this error and to collect data that reduces it. However, a correct sign does not imply that a model is safe to use. With bursts, only a small part of the true effect is recovered over five steps with a single frame, and the sign is wrong for latent models with three frames and the previous actions. In planning, even the model with noise and visible motion often results in a crash. Therefore, the models in this work should not be used to control a real vehicle. In addition, varying the actions of a real vehicle close to other cars is dangerous, and we therefore only vary the actions in simulation and in replays of recorded driving.

\section*{ICWM Paper Checklist}

\begin{enumerate}

\item {\bf Claims}
    \item[] Question: Do the main claims made in the abstract and introduction accurately reflect the paper's contributions and scope?
    \item[] Answer: \answerYes{}
    \item[] Justification: The abstract and Sec.~\ref{sec:intro} state the contributions, which are supported by the analysis in Secs.~\ref{sec:theory} and~\ref{sec:excitation} and by the experiments in Secs.~\ref{sec:setup} and~\ref{sec:recorded}. They also state that the correction is shown in the simulator and in replays of recorded driving, and that with a single frame, bursts recover little of the true effect over multiple steps.

\item {\bf Limitations}
    \item[] Question: Does the paper discuss the limitations of the work performed by the authors?
    \item[] Answer: \answerYes{}
    \item[] Justification: Secs.~\ref{sec:setup}, \ref{sec:recorded} and~\ref{sec:discussion} discuss that bursts recover only a small part of the effect over multiple steps with a single frame and require a simulator whose state can be copied, that noise is only added to recorded driving in replay and not on a real vehicle, that the regressions on recorded positions are affected by errors, and that simple rendering and frozen encoders are used. The limits of the gap probe are discussed in Appendix~\ref{app:sensors}.

\item {\bf Theory assumptions and proofs}
    \item[] Question: For each theoretical result, does the paper provide the full set of assumptions and a complete (and correct) proof?
    \item[] Answer: \answerYes{}
    \item[] Justification: The assumptions of the linear model are stated in Secs.~\ref{sec:theory} and~\ref{sec:excitation} and Appendix~\ref{app:derivations}, which also gives all the derivations. Since the simulator is not linear, we use the model only for signs and trends, as stated in Sec.~\ref{sec:theory:floor}.

    \item {\bf Experimental result reproducibility}
    \item[] Question: Does the paper fully disclose all the information needed to reproduce the main experimental results of the paper to the extent that it affects the main claims and/or conclusions of the paper (regardless of whether the code and data are provided or not)?
    \item[] Answer: \answerYes{}
    \item[] Justification: The simulator, data, sensors, world model and evaluation are described in Sec.~\ref{sec:setup} for the simulator and in Sec.~\ref{sec:recorded} for recorded driving, and all settings are given in Appendices~\ref{app:implementation} and~\ref{app:logs}.
    \item[] Guidelines:
    \begin{itemize}
        \item The answer NA means that the paper does not include experiments.
        \item If the paper includes experiments, a No answer to this question will not be perceived well by the reviewers: Making the paper reproducible is important, regardless of whether the code and data are provided or not.
        \item If the contribution is a dataset and/or model, the authors should describe the steps taken to make their results reproducible or verifiable. 
        \item Depending on the contribution, reproducibility can be accomplished in various ways. For example, if the contribution is a novel architecture, describing the architecture fully might suffice, or if the contribution is a specific model and empirical evaluation, it may be necessary to either make it possible for others to replicate the model with the same dataset, or provide access to the model. In general. releasing code and data is often one good way to accomplish this, but reproducibility can also be provided via detailed instructions for how to replicate the results, access to a hosted model (e.g., in the case of a large language model), releasing of a model checkpoint, or other means that are appropriate to the research performed.
        \item While ICWM does not require releasing code, the conference does require all submissions to provide some reasonable avenue for reproducibility, which may depend on the nature of the contribution. For example
        \begin{enumerate}
            \item If the contribution is primarily a new algorithm, the paper should make it clear how to reproduce that algorithm.
            \item If the contribution is primarily a new model architecture, the paper should describe the architecture clearly and fully.
            \item If the contribution is a new model (e.g., a large language model), then there should either be a way to access this model for reproducing the results or a way to reproduce the model (e.g., with an open-source dataset or instructions for how to construct the dataset).
            \item We recognize that reproducibility may be tricky in some cases, in which case authors are welcome to describe the particular way they provide for reproducibility. In the case of closed-source models, it may be that access to the model is limited in some way (e.g., to registered users), but it should be possible for other researchers to have some path to reproducing or verifying the results.
        \end{enumerate}
    \end{itemize}

\item {\bf Open access to data and code}
    \item[] Question: Does the paper provide open access to the data and code, with sufficient instructions to faithfully reproduce the main experimental results, as described in supplemental material?
    \item[] Answer: \answerYes{}
    \item[] Justification: The code, the training images and the models for the main results in the simulator are available at the links in Appendix~\ref{app:implementation}, together with instructions. The models trained with bursts are not included, but can be trained with the code. The code also covers the regression on five of the nine recorded datasets and the world models on highD. The other experiments, such as the world models on NGSIM and on camera images, are not part of the code, and their settings are given in Appendices~\ref{app:implementation}, \ref{app:logs} and~\ref{app:images}. The recorded datasets are available from their creators, some of them on request for non-commercial research.
    \item[] Guidelines:
    \begin{itemize}
        \item The answer NA means that paper does not include experiments requiring code.
        \item Please see the ICWM code and data submission guidelines (as published by the ICWM organizers) for more details.
        \item While we encourage the release of code and data, we understand that this might not be possible, so ``No'' is an acceptable answer. Papers cannot be rejected simply for not including code, unless this is central to the contribution (e.g., for a new open-source benchmark).
        \item The instructions should contain the exact command and environment needed to run to reproduce the results. See the ICWM code and data submission guidelines for more details.
        \item The authors should provide instructions on data access and preparation, including how to access the raw data, preprocessed data, intermediate data, and generated data, etc.
        \item The authors should provide scripts to reproduce all experimental results for the new proposed method and baselines. If only a subset of experiments are reproducible, they should state which ones are omitted from the script and why.
        \item Providing as much information as possible in supplemental material (appended to the paper) is recommended, but including URLs to data and code is permitted.
    \end{itemize}

\item {\bf Experimental setting/details}
    \item[] Question: Does the paper specify all the training and test details (e.g., data splits, hyperparameters, how they were chosen, type of optimizer, etc.) necessary to understand the results?
    \item[] Answer: \answerYes{}
    \item[] Justification: The data splits, hyperparameters and optimizer are given in Secs.~\ref{sec:setup} and~\ref{sec:recorded} and Appendices~\ref{app:implementation} and~\ref{app:logs}, along with how the settings were chosen using preliminary runs on separate seeds.

\item {\bf Experiment statistical significance}
    \item[] Question: Does the paper report error bars suitably and correctly defined or other appropriate information about the statistical significance of the experiments?
    \item[] Answer: \answerYes{}
    \item[] Justification: We report 95\% $t$-intervals over seeds, where the seed determines the traffic, the initialization and the test states. Most $p$ values are obtained from one-sided $t$-tests with Holm's correction, which assume normally distributed differences and are confirmed using exact sign-flip permutation tests for the main models, while trends use rank tests (Sec.~\ref{sec:setup:model} and Appendix~\ref{app:tests}). For the regressions on recorded driving, the intervals are obtained by resampling recordings, and for the further models we show the lowest and highest seed.

\item {\bf Experiments compute resources}
    \item[] Question: For each experiment, does the paper provide sufficient information on the computer resources (type of compute workers, memory, time of execution) needed to reproduce the experiments?
    \item[] Answer: \answerYes{}
    \item[] Justification: The type of GPU, the memory, the time for each model and the total time are given in Appendix~\ref{app:implementation} for the main models, the further models, the added experiments, the models on recorded driving and the preliminary runs.
    
\item {\bf Code of ethics}
    \item[] Question: Does the research conducted in the paper conform, in every respect, with the ICWM Code of Ethics (as published by the ICWM organizers)?
    \item[] Answer: \answerYes{}
    \item[] Justification: This work uses a simulator and existing datasets of recorded driving, and does not involve human participants. We only use the motion of the vehicles and the view of the road ahead, and do not identify any person or vehicle. We are not aware of any conflict with the Code of Ethics.
    \item[] Guidelines:
    \begin{itemize}
        \item The answer NA means that the authors have not reviewed the ICWM Code of Ethics.
        \item If the authors answer No, they should explain the special circumstances that require a deviation from the Code of Ethics.
    \end{itemize}

\item {\bf Broader impacts}
    \item[] Question: Does the paper discuss both potential positive societal impacts and negative societal impacts of the work performed?
    \item[] Answer: \answerYes{}
    \item[] Justification: Both are discussed in Appendix~\ref{app:impact}.
    
\item {\bf Safeguards}
    \item[] Question: Does the paper describe safeguards that have been put in place for responsible release of data or models that have a high risk for misuse (e.g., pretrained language models, image generators, or scraped datasets)?
    \item[] Answer: \answerNA{}
    \item[] Justification: The released models only predict latents or simple images of the cars seen from above, and all released images are simulated, such that they do not pose a high risk for misuse.

\item {\bf Licenses for existing assets}
    \item[] Question: Are the creators or original owners of assets (e.g., code, data, models), used in the paper, properly credited and are the license and terms of use explicitly mentioned and properly respected?
    \item[] Answer: \answerYes{}
    \item[] Justification: The creators of the simulator, the datasets and the code that we use are cited, and the licenses and terms of use are given in Appendix~\ref{app:implementation}.

\item {\bf New assets}
    \item[] Question: Are new assets introduced in the paper well documented and is the documentation provided alongside the assets?
    \item[] Answer: \answerYes{}
    \item[] Justification: The code, the tool, the models and the data are documented in their repositories (Appendix~\ref{app:implementation}), including the training, the licenses and the limitations. All released images are simulated and do not show any person.
    \item[] Guidelines:
    \begin{itemize}
        \item The answer NA means that the paper does not release new assets.
        \item Researchers should communicate the details of the dataset/code/model as part of their submissions via structured templates. This includes details about training, license, limitations, etc. 
        \item The paper should discuss whether and how consent was obtained from people whose asset is used.
    \end{itemize}

\item {\bf Crowdsourcing and research with human subjects}
    \item[] Question: For crowdsourcing experiments and research with human subjects, does the paper include the full text of instructions given to participants and screenshots, if applicable, as well as details about compensation (if any)? 
    \item[] Answer: \answerNA{}
    \item[] Justification: This work does not involve crowdsourcing or research with human subjects. The recordings are taken from existing datasets.
    \item[] Guidelines:
    \begin{itemize}
        \item The answer NA means that the paper does not involve crowdsourcing nor research with human subjects.
        \item Including this information in the supplemental material is fine, but if the main contribution of the paper involves human subjects, then as much detail as possible should be included in the main paper. 
        \item According to the ICWM Code of Ethics, workers involved in data collection, curation, or other labor should be paid at least the minimum wage in the country of the data collector. 
    \end{itemize}

\item {\bf Institutional review board (IRB) approvals or equivalent for research with human subjects}
    \item[] Question: Does the paper describe potential risks incurred by study participants, whether such risks were disclosed to the subjects, and whether Institutional Review Board (IRB) approvals (or an equivalent approval/review based on the requirements of your country or institution) were obtained?
    \item[] Answer: \answerNA{}
    \item[] Justification: This work does not involve crowdsourcing or research with human subjects.
    \item[] Guidelines:
    \begin{itemize}
        \item The answer NA means that the paper does not involve crowdsourcing nor research with human subjects.
        \item Depending on the country in which research is conducted, IRB approval (or equivalent) may be required for any human subjects research. If you obtained IRB approval, you should clearly state this in the paper. 
        \item We recognize that the procedures for this may vary significantly between institutions and locations, and we expect authors to adhere to the ICWM Code of Ethics and the guidelines for their institution. 
    \end{itemize}

\end{enumerate}

\end{document}